\documentclass[acmsmall,screen]{acmart}

\AtBeginDocument{%
  }

\setcopyright{acmlicensed}
\copyrightyear{2026}
\acmYear{2026}
\acmDOI{XXXXXXX.XXXXXXX}

\acmJournal{TECS}
\acmVolume{1}
\acmNumber{1}
\acmArticle{}
\acmMonth{12}

\usepackage{amsmath}
\usepackage{amsfonts}
\usepackage{tikz}
\usepackage{graphicx}
\usepackage{booktabs}
\usepackage{textcomp}
\usepackage{listings}
\usepackage{xcolor}
\usepackage[capitalise,noabbrev]{cleveref}
\usepackage{multirow}
\usepackage{soul}
\usepackage{algorithm}
\usepackage{algpseudocode}
\usepackage{colortbl}
\usepackage{bm}
\usepackage{float}
\usepackage{CJK}
\usepackage{caption}
\usepackage{subcaption}
\usepackage{algorithmicx}
\usepackage{url}
\usepackage{todonotes}

\usepackage{placeins}
\usetikzlibrary{calc}
\usetikzlibrary{automata, arrows.meta, positioning, patterns}

\usepackage{diagbox}

\usepackage{xcolor}

\lstdefinelanguage{RISCV}{
    morekeywords={LW, SW, ADD, SUB, BEQ},
    sensitive=true,
    morecomment=[l]{\#}
}

\lstdefinestyle{riscvstyle}{
    language=RISCV,
    basicstyle=\ttfamily\footnotesize,
    lineskip=-1.5pt,
    keywordstyle=\color{blue}\bfseries,
    commentstyle=\color{green!50!black},
    numbers=left,
    numbersep=5pt,
    xleftmargin=2em,
    breaklines=true,
    moredelim=**[is][\color{red}\bfseries]{@}{@}
}

\newcommand{\cmmnt}[1]{}

\newcommand{\flag}[1]{{\leavevmode\color{red}#1}}
\crefname{lstlisting}{Code}{Codes}
\Crefname{lstlisting}{Code}{Codes}
\providecommand{\code}[1]{\texttt{#1}}
\usepackage{pgfplots}
\pgfplotsset{compat=1.17}
\newcommand{\nofit}[1]{{\color{gray!80!black}\textit{no fit}\,{\scriptsize(+#1)}}}
\newcommand{\cmark}{\ding{51}}
\newcommand{\xmark}{\ding{55}}
\usepackage{pifont}

\begin{document}

\title{SLICE: Portable Intermittent Neural Inference with Application-Controlled Persistence}

\author{Bobby~Labonite}
\email{blabo@uic.edu}
\affiliation{%
  \department{Department of Electrical and Computer Engineering}
  \institution{University of Illinois Chicago}
  \city{Chicago}
  \state{IL}
  \country{USA}
}

\author{Gonzalo~Hartstein}
\email{ghart5@uic.edu}
\affiliation{%
  \department{Department of Electrical and Computer Engineering}
  \institution{University of Illinois Chicago}
  \city{Chicago}
  \state{IL}
  \country{USA}
}

\author{Sepehr Tabrizchi}
\email{stabr@uic.edu}
\affiliation{%
  \department{Department of Electrical and Computer Engineering}
  \institution{University of Illinois Chicago}
  \city{Chicago}
  \state{IL}
  \country{USA}
}

\author{Arman Roohi}
\correspondingauthor
\email{aroohi@uic.edu}
\affiliation{%
  \department{Department of Electrical and Computer Engineering}
  \institution{University of Illinois Chicago}
  \city{Chicago}
  \state{IL}
  \country{USA}
}

\renewcommand{\shortauthors}{Labonite et al.}

\begin{abstract}
Energy-harvesting sensor nodes need neural inference that is both efficient and able to survive power failures. Embedded inference frameworks such as TensorFlow Lite Micro (TFLM) run quantized models efficiently but cannot resume an interrupted inference. 
Existing intermittent inference frameworks often couple persistence with computation, increasing NVM traffic, energy overhead, and memory wear while limiting hardware portability.
Our key observation is that a stop point and a recovery point need not coincide. We present SLICE, a portable inference framework that separates where computation can stop, what must be preserved there, and when the application preserves it. An efficient int8 engine with static model deployment and hardware-accelerated kernels executes a model in resumable work units behind an explicit cursor; a separate library saves only the live state at a unit boundary when the application asks for it and restores it after power returns; and a new platform needs only an NVM backend and, optionally, accelerated kernels. On an FRAM-based MSP430FR5994, SLICE runs 5.9--14.3$\times$ faster than a CPU-based TFLM port and 1.16--4.58$\times$ faster than Lupe's default checkpoint-enabled build, supports CNNs with up to 2.4$\times$ as many weights as the evaluated intermittent frameworks and 11\% more than TFLM, and accommodates ResNet-8, which none of the evaluated baselines can fit at \texttt{-O2}. On an MRAM-based Ambiq Apollo4, it runs 1.58$\times$ faster than TFLM with CMSIS-NN kernels. With its activations in SRAM, under injected power failures with one checkpoint per inference, it writes 88--116$\times$ fewer NVM words than Lupe and 322--3,409$\times$ fewer than TAILS, HAWAII, and SONIC, and when warned of each failure it keeps its writes proportional to the failures with almost no repeated work. On the Apollo4, a SLICE-based camera pipeline
preserves acquisition progress across two physical power failures and successfully completes inference.
\end{abstract}



\maketitle

\section{Introduction}
\label{sec:intro}
Energy-harvesting sensor nodes can execute neural inference close to the data source, but their available energy may be insufficient to complete an inference in one powered interval. Restarting after each outage discards useful computation and can prevent long jobs from completing. An intermittent inference runtime must therefore preserve progress across power failures, without letting the cost of preservation dominate the useful work.
Existing intermittent computing systems preserve execution progress through compiler-assisted, reactive, or task-based mechanisms~\cite{mementos,hibernus,alpaca,rise,sarvestani2025rl,arise}.
Two kinds of systems address parts of this problem. Embedded inference frameworks such as TFLM and CMSIS-NN execute quantized models efficiently on many microcontrollers~\cite{David2021TFLMProceedings,lai2018cmsisnn}, but they cannot resume an interrupted inference. Intermittent inference frameworks can, by coupling persistence with computation. SONIC and TAILS make every loop iteration of their kernels safe to repeat by persisting loop state and outputs, and HAWAII records a footprint for every accelerator sub-operation~\cite{gobieski2019sonic,kang2020hawaii}. Lupe compiles a model into a program that logs progress throughout the network~\cite{xiang2025lupe}. In each case, every step of execution also maintains recoverable state in NVM. This coupling creates three challenges.

\emph{Computational efficiency.} Because persistence lives inside the kernels or generated code, every operator needs an intermittent-safe implementation, and that implementation also maintains recoverable state while it computes. Numeric format, operator coverage, latency, and model capacity follow from these implementations: on the MSP430FR5994, the largest CNN that SONIC, TAILS, HAWAII, or Lupe can link has at most 86,521 weights, none of them fits our residual ResNet-8, and the fixed-point formats of HAWAII and TAILS cannot run our depthwise keyword-spotting network correctly (\cref{sec:eval-performance}).

\emph{Persistence efficiency.} NVM traffic grows with the work, not with the failures. These frameworks write NVM throughout every inference, whether or not power fails, and they concentrate the writes on a few control variables and buffers. On our eight-layer test CNN, the most-written NVM word receives $6.4\times10^{4}$ (Lupe) to $5.8\times10^{6}$ (SONIC) writes per inference (\cref{sec:eval-intermittency}). Every write costs energy and write time and consumes the endurance of the cell it hits; on a memory with limited write endurance, such as the embedded MRAM of the Ambiq Apollo4, rated for $10^{5}$ program cycles~\cite{apollo4ds}, the most frequently written word would exceed its rated endurance within two inferences (Fig.~\ref{fig:endurance}).

\emph{Generality and flexibility.} The evaluated intermittent frameworks tightly couple
recovery to the MSP430's FRAM and LEA, limiting portability and application-level control over checkpoint timing and coordinated sensing and inference persistence.

Our key observation is that a stop point and a recovery point need not coincide. An inference engine can therefore separate three decisions: where computation can stop, what must be preserved there, and when the application preserves it. It can stop at fine-grained work-unit boundaries without writing NVM at every one. At such a boundary, the state required to resume, namely the cursor, the inputs still needed, the completed outputs, and any open partial sums, is small and can be derived from the cursor and the layer descriptors; the dataflow, that is, the loop order, determines which of these values are live. Persistence can therefore be a service that the application invokes at chosen boundaries rather than a property of every kernel. NVM writes for persistence then scale with the number of checkpoints rather than with the work, the engine can use ordinary fast kernels, and the same engine ports to another microcontroller through a small NVM backend.

We present SLICE, a portable inference framework built on this observation and designed around three complementary objectives: efficient execution of quantized neural networks, flexible and low-overhead persistence, and portability across hardware platforms and memory technologies. Its efficiency comes from compact int8 model deployment, static memory allocation, and hardware-accelerated kernels, and decoupling lets those kernels spend their time on arithmetic and data movement rather than on maintaining recoverable state. Making an inference intermittent then takes two persistence calls, a save and a restore, rather than a rewrite of every kernel; the application decides when to save. The same engine runs ordinary, uninterrupted inference. A host exporter converts a quantized TensorFlow Lite model into constant C arrays and a static memory plan. On the device, an int8 engine executes the model in resumable work units: a call \code{nn\_step(ctx, n)} runs at most $n$ units and returns at a coherent boundary. Persistence is a separate library built around two operations: a save writes the live state at the current boundary into alternating NVM slots, and a restore returns the newest valid record after power returns; two housekeeping calls initialize the slots and retire a finished job (\cref{lst:api}). Output-stationary (OS) and input-stationary (IS) dataflows define the work unit and therefore trade checkpoint granularity against checkpoint size. A platform supplies only a small NVM backend and, optionally, accelerated dot-product kernels; the exporter, the engine, the checkpoint library, and the application interface are the same everywhere. In this paper we use two representative platforms: an MSP430FR5994, an FRAM-based microcontroller with the LEA vector accelerator, and an Ambiq Apollo4, an MRAM-based Arm Cortex-M4 microcontroller with SIMD instructions.

We evaluate SLICE against SONIC, TAILS, HAWAII, Lupe, and TFLM on the MSP430FR5994, the platform that SONIC, TAILS, HAWAII, and Lupe all target, against TFLM with CMSIS-NN kernels on the Apollo4, on a common host harness that injects power failures, and on an Apollo4 camera prototype under real power failures. Under constant power, SLICE achieves the lowest
latency among the evaluated configurations: 1.16--4.58$\times$ faster than Lupe's default checkpoint-enabled build, 1.22--1.71$\times$ faster than HAWAII, and 5.9--14.3$\times$ faster than a CPU-based TFLM port; on the Apollo4 its engine is 1.58$\times$ faster than TFLM with CMSIS-NN kernels. It fits a 164,924-weight CNN, up to 2.4$\times$ the largest model of the intermittent frameworks and 11\% more than TFLM, and it is the only evaluated intermittent framework that fits ResNet-8 at \texttt{-O2}. With its activations in SRAM, under injected failures with one checkpoint per inference, it writes 88--116$\times$ fewer NVM words than Lupe and 322--3,409$\times$ fewer than TAILS, HAWAII, and SONIC; with three checkpoints, which halve the repeated work, it still writes 30--44$\times$ fewer than Lupe, and with a warned save at each failure it repeats almost no work while writing 16--19$\times$ fewer words than Lupe even at eight failures per inference. With its activations in FRAM, it still writes 11\(\times\) fewer words than Lupe on our eight-layer test CNN. On the MRAM-based Apollo4, a camera pipeline saves a partially acquired frame, survives two physical brownouts, and completes the classification.

This paper makes the following contributions:\vspace{-1em}
\begin{enumerate}
\item \textbf{Efficient resumable inference engine.} A compact int8 engine with static model deployment, hardware acceleration, and fine-grained coherent execution boundaries, supporting sequential and residual networks with padded, strided, depthwise, and pointwise convolutions (\cref{subsec:engine}).
\item \textbf{Dataflow-defined live-state management.} Output- and input-stationary execution that derives the state required for recovery from the execution cursor and the computational dependencies (\cref{subsec:checkpointing}).
\item \textbf{Application-controlled persistence.} An independent save-and-restore library with an alternating-slot commit protocol that lets the application control checkpoint timing, exposing the trade-offs among NVM traffic, recomputation, and available energy (\cref{subsec:interface}).
\item \textbf{Portable inference framework.} A common model deployment, execution, and persistence interface, demonstrated on an FRAM-based MSP430 and an MRAM-based Apollo4 with different acceleration mechanisms (\cref{subsec:camera}).
\end{enumerate}
The evaluation in \cref{sec:eval} validates each contribution in turn: inference performance and model capacity, NVM writes and endurance, dataflow and checkpoint cost, and system validation.

\section{Background and Related Work}
\label{sec:background}
\subsection{Embedded and Intermittent Neural Inference}
\label{subsec:bg-inference}
\noindent \textbf{Embedded inference frameworks.}
TFLM and CMSIS-NN provide established quantized execution and optimized Arm kernels~\cite{David2021TFLMProceedings,lai2018cmsisnn}. Capuchin provides host encoding and device-side model generation for 16-bit microcontrollers, including static activation-buffer reuse~\cite{Zhang2022Capuchin,capuchin}. 
MCUNet further improves inference efficiency and model capacity through hardware-aware architecture search and memory optimization~\cite{mcunet}.
Their strength is model deployment on constrained hardware; the evaluated interfaces do not supply persistent intra-inference continuation. SLICE keeps their deployment flow, a quantized TFLite model compiled into static arrays, and adds resumable execution and application-controlled persistence on top of it. \cmmnt{Export and static buffering are consequently useful infrastructure in SLICE, rather than independent novelty claims.}

\noindent \textbf{Intermittent execution.}
An intermittent runtime must preserve both the values needed by the remaining computation and enough control state to identify that computation. Retaining a loop index without its corresponding partial result can skip work; retaining a partially updated result with an old index can apply an update twice. Correct recovery consequently depends on consistent publication of data and control state, not solely on selecting frequent interruption points.
Three costs should be distinguished: arithmetic and data movement during ordinary execution, persistence during failure-free execution, and recovery plus replay after an outage. A runtime can improve total performance through any of these components. Its safe execution interval must also fit the available energy under its stated assumptions. These distinctions organize the comparison below; Table~\ref{tab:prior-work} summarizes the four closest systems and SLICE.

\subsection{The Cost of Continuous Persistence}
\label{subsec:endurance}
\begin{figure}[t]
\centering
\begin{tikzpicture}
\begin{axis}[
  ybar, width=0.6\columnwidth, height=4.4cm,
  bar width=7pt, enlarge x limits=0.15,
  ymode=log, log origin=infty,
  ymin=1e-2, ymax=1e16,
  ytick={1e-2,1e0,1e4,1e8,1e12,1e16},
  ylabel={Inferences to rated endurance},
  symbolic x coords={SONIC,HAWAII,TAILS,Lupe,SLICE},
  xtick=data, tick label style={font=\footnotesize},
  label style={font=\footnotesize},
  legend style={font=\footnotesize, at={(0.5,1.03)}, anchor=south,
                legend columns=2, draw=none, fill=none},
  legend image code/.code={\draw[#1] (0cm,-0.1cm) rectangle (0.2cm,0.1cm);},
]
\addplot[fill=gray!35, draw=black] coordinates
  {(SONIC,1.72e8) (HAWAII,1.72e9) (TAILS,3.85e9) (Lupe,1.56e10) (SLICE,3.33e14)};
\addplot[fill=blue!70!black, draw=black] coordinates
  {(SONIC,1.72e-2) (HAWAII,1.72e-1) (TAILS,3.85e-1) (Lupe,1.56) (SLICE,3.33e4)};
\legend{FRAM ($10^{15}$ cycles), Limited NVM ($10^{5}$ cycles)}
\draw[dashed, red!70!black] (rel axis cs:0,0.111) -- (rel axis cs:1,0.111)
  node[pos=0.1, above, font=\scriptsize] {one inference};
\end{axis}
\end{tikzpicture}
\vspace{-1em}
\caption{Analytical projection of the inferences until the most-written NVM word reaches its rated endurance, obtained by applying each rating to the writes per inference measured on cnn8 (\cref{sec:eval-intermittency}). The high endurance of FRAM accommodates the observed write patterns for long operating lifetimes, whereas a $10^{5}$-cycle memory, such as the embedded MRAM of the Apollo4, imposes far tighter limits on continuously persisting implementations.}
\label{fig:endurance}
\vspace{-1.5em}
\end{figure}
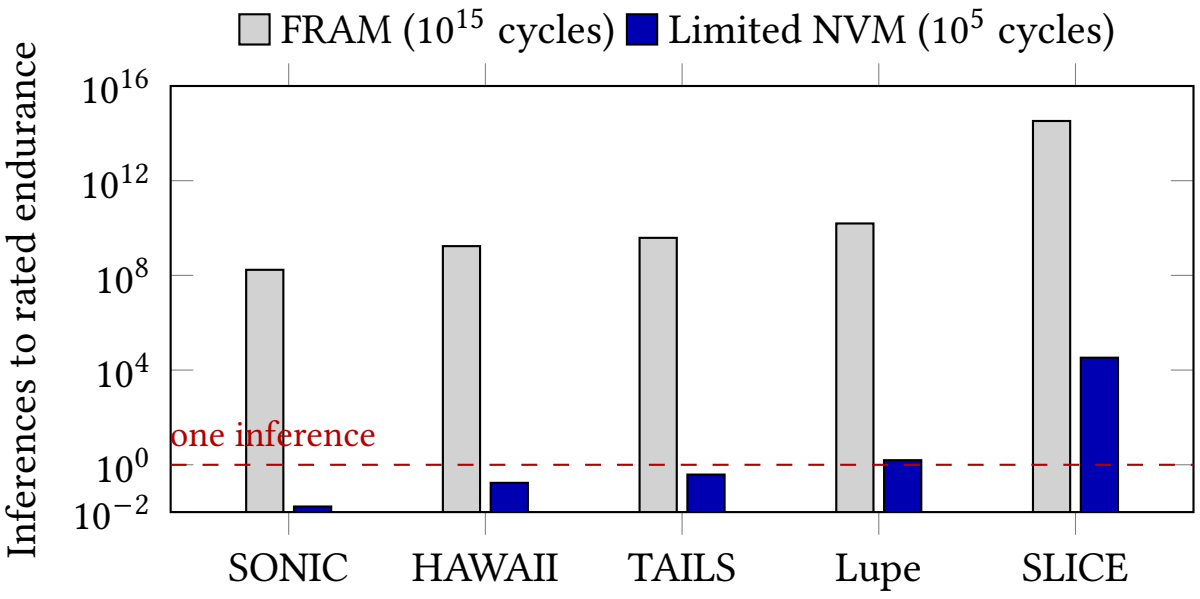

A runtime that persists progress continuously writes NVM at a rate proportional to the work it protects, and it concentrates those writes on a few control variables and buffers that are rewritten at every step \cite{diac,always,angizi2026harvesting,react}. This traffic has two costs. It spends energy and write time on every inference, even when no failure occurs: under our energy model, NVM stores account for an estimated 13\% of Lupe's energy on this network and more for the other systems (\cref{sec:eval-intermittency}). It also consumes endurance, and because the writes are concentrated, the lifetime of the memory is set by its most frequently written word. \Cref{fig:endurance} projects each system's measured writes to that word onto two endurance ratings. FRAM accommodates these patterns for at least $1.7\times10^{8}$ inferences, but on a memory rated for $10^{5}$ cycles, such as the embedded MRAM of the Apollo4~\cite{apollo4ds}, the most frequently written word of SONIC, TAILS, and HAWAII would exceed its rating within the first inference and Lupe's within the second, whereas SLICE's would last $3.3\times10^{4}$ inferences with two slots. When its activations fit in SRAM, SLICE writes to NVM only when the application asks (for checkpoints, and for the result commit and retirement that end a job), so SLICE does not rely on a memory with very high write endurance; see \cref{sec:eval-intermittency} for the case where SRAM is too small and the activations must reside in NVM.
TotalRecall similarly addresses persistence overhead by exploiting SRAM data remanence~\cite{forget}. 

\subsection{Existing Intermittent Inference Frameworks}
\label{subsec:bg-frameworks}
\noindent \textbf{SONIC.}
SONIC retains loop indices in non-volatile memory and makes interrupted iterations safe to repeat through loop-ordered buffering or sparse undo-logging~\cite{gobieski2019sonic}. This avoids committing an entire software task after every iteration and supports progress inside long inference loops. Its strength is a computation-aware recovery mechanism with explicit handling of repeated updates. The cost is persistent control and data traffic and buffering or logging appropriate to each kernel. SONIC supplies the CPU implementation; accelerator efficiency is addressed by TAILS.

\noindent \textbf{TAILS.}
TAILS extends this approach with DMA and the MSP430 LEA. A startup calibration reduces the tile size until data movement, acceleration, and result preservation complete within the energy buffer~\cite{gobieski2019sonic}. It therefore combines recoverability with hardware throughput, while retaining costs for accelerator setup, transfers, and runtime state management. Calibration selects a tile for subsequent execution rather than an application-selected checkpoint schedule. Lupe later shows that repeated preparation inside library calls and remaining task machinery leave substantial optimization opportunities~\cite{xiang2025lupe}. \cmmnt{That evidence concerns the evaluated implementations; it does not imply that every tiled or task-based design incurs the same overhead.} \cmmnt{SLICE's dense LeNet comparison also does not exercise the sparse paths emphasized by SONIC and TAILS.}

\noindent \textbf{HAWAII.}
HAWAII captures completed accelerator sub-operation outputs and progress counters in persistent memory while an accelerator operation is running. On recovery, those footprints identify the remaining inputs and accelerator configuration~\cite{kang2020hawaii}. This is an important capability: an accelerator operation can span power cycles without exposing its internal state or requiring the entire operation to complete atomically. The MSP430 implementation uses timers and DMA to preserve footprints concurrently with LEA execution.
This benefit depends on observable intermediate outputs, suitable output timing, and enough energy for the indivisible sub-operation. Monitoring, preservation traffic, and refetching still incur costs. \cmmnt{The original design permits aggregating multiple sub-operations per preservation event; it should not be characterized as inherently requiring a fixed one-result checkpoint frequency.}
Lupe's evaluation identifies additional limitations in the HAWAII implementation it extends: missing operators, large temporary-buffer requirements, and restrictions associated with the LEA scratchpad~\cite{xiang2025lupe}. \cmmnt{These are implementation and memory-scaling concerns, rather than proof that footprinting cannot support those operators. They also cannot be treated as advantages of SLICE by themselves.}
 Unlike HAWAII's accelerator-internal progress capture, SLICE returns control only after a work unit, including its accelerator calls, completes, and it writes checkpoints to NVM only when the application calls a save.

\noindent \textbf{Lupe.}
Lupe is a particularly close comparison because it addresses both ordinary execution cost and intermittent execution overhead~\cite{xiang2025lupe}. It converts ONNX models into MSP430 programs through construction, calibration, and checkpoint insertion. Construction moves reusable LEA setup outside repeated calls, batches accelerator operations, and selects efficient data-movement implementations. Calibration measures alternative layer implementations, such as FIR- and MAC-based convolution, and chooses the fastest candidate for each layer. Thus, Lupe's adaptive layer generation is a deployment-time selection process, not an online energy-policy decision.

For persistence, Lupe applies loop continuation within layers and switch-based continuation across layers and internal stages. Treating the inference as one task removes task transitions within the generated DNN. Its atomic logging first stages output data in a temporary persistent buffer, then publishes a control-variable update containing a commit bit, installs the output, and clears the bit. Recovery completes an interrupted installation from the staged data. \cmmnt{This is more specific than writing an unspecified multiword header last.} Every transition between loop iterations, layers, and internal stages therefore writes NVM, so Lupe's persistence traffic grows with the work it protects (\cref{sec:eval-intermittency}).
The logging protocol explicitly assumes atomic individual-variable writes, ordered execution, a single changed control variable at each transition, and control values confined to the available 15-bit range.\cmmnt{These conditions explain the protocol's scope; they are not evidence of a correctness defect.} Porting the protocol requires establishing equivalent guarantees for the target memory and generated control flow. \cmmnt{Lupe bounds its temporary data buffer by the LEA scratchpad in the evaluated design and can use much less for particular implementations. SLICE's two full live-state slots therefore cannot be presumed to use less memory.} Like SONIC, TAILS, and HAWAII, Lupe targets the MSP430's FRAM and LEA, and its logging was designed and evaluated only on FRAM.\cmmnt{Lupe reports mean continuous-power speedups of 12.36$\times$ over TAILS and 2.22$\times$ over its evaluated HAWAII implementation, and reductions of 96.65\% and 71.15\% in the corresponding intermittent-runtime overheads. These are different metrics: the overhead reductions are not reductions in total inference latency.} Lupe also supports\cmmnt{Its support for} padded, strided, depthwise, pointwise, and residual computations, demonstrated\cmmnt{is demonstrated} on five models. SLICE runs each of these computations on the MSP430FR5994, in the keyword-spotting DS-CNN (padded, strided, depthwise, and pointwise convolutions) and in ResNet-8 (residual additions).
\cmmnt{Two evaluation boundaries matter when comparing the systems. Lupe studies intermittence using timer-triggered software reboots; its energy measurements for intermittent-safe programs use continuous power without reboots. Those experiments quantify execution and logging costs, but do not characterize a voltage-controlled harvested-source replay. Our intermittency study likewise uses simulated failures on a host, and our hardware power-failure experiment is a single-platform demonstration rather than a comparison.} Lupe studies intermittency using timer-triggered software reboots and measures energy under continuous power. 
Caronti et al.~\cite{rev1} support intermittent inference on the MAX78000 through selective checkpointing. SLICE instead exposes dataflow-defined intra-layer boundaries and application-controlled persistence through a portable interface.
\cmmnt{Lupe reports task accuracy after fixed-point conversion, rather than universal bit-exact equivalence to its floating-point models; Lupe's Table~2 includes a 1.13 percentage-point decrease for MobileNetV2. SLICE's exactness claims likewise apply only to the designated integer reference. A valid comparison must align the model, numeric semantics, and power experiment.}

\begin{table*}[t]
\centering
\caption{How the closest intermittent inference systems persist progress. Entries describe the cited designs and the current SLICE implementation; performance is compared in \cref{sec:eval-performance,sec:eval-intermittency}.}
\vspace{-1em}
\label{tab:prior-work}
\footnotesize
\setlength{\tabcolsep}{4pt}
\scalebox{0.95}{
\begin{tabular}{@{}l>{\raggedright\arraybackslash}p{0.2\textwidth}>{\raggedright\arraybackslash}p{0.085\textwidth}c>{\raggedright\arraybackslash}p{0.095\textwidth}>{\raggedright\arraybackslash}p{0.12\textwidth}>{\raggedright\arraybackslash}p{0.2\textwidth}@{}}
\toprule
System & Where progress is persisted & NVM writes grow with & \shortstack{App. decides\\when to save} & Model input & Platform (NVM) & Main cost \\
\midrule
SONIC~\cite{gobieski2019sonic} & Loop state inside every kernel iteration & Work & \xmark & Own format & MSP430 (FRAM) & Persistent accesses in every iteration \\
TAILS~\cite{gobieski2019sonic} & Loop state and outputs of each LEA tile & Work & \xmark & Own format & MSP430 (FRAM) & Per-tile setup, transfer, and logging \\
HAWAII~\cite{kang2020hawaii} & Footprint of every LEA sub-operation & Work & \xmark & Model table & MSP430 (FRAM) & Footprint writes during every accelerator call \\
Lupe~\cite{xiang2025lupe} & Logging inserted into generated code & Work & \xmark & ONNX & MSP430 (FRAM) & Logging at every transition; board calibration \\
\rowcolor{blue!6}SLICE & Live state at an application-chosen work-unit boundary & Checkpoints & \cmark & TFLite & Compatible MCUs with sufficient memory and an NVM backend (here: MSP430/FRAM, Apollo4/MRAM) & Work repeated since the last checkpoint \\
\bottomrule
\end{tabular}
\vspace{-2.5em}
}
\end{table*}

\subsection{Complementary Approaches}
\noindent \textbf{Energy-budget adaptation.}
Budget RNNs combine a leveled recurrent model, adaptive input acquisition, and feedback control to allocate an energy budget across predictions~\cite{kannan2021budget}. This offers an accuracy--energy trade-off by changing how much input and computation a prediction uses. It addresses a different question from preserving a fixed inference across outages. BISen and SunSift connect batteryless inference and sensing decisions to available energy and information value~\cite{bisen,sunsift}. Such energy- and information-aware policies are natural clients of SLICE's save and restore calls; the camera prototype in \cref{sec:eval-camera} uses a BISen-style policy.
Complementary efforts explore checkpoint-free adaptive inference and energy-efficient batteryless inference configurations~\cite{islam,sweet}.

\noindent \textbf{Checkpoint placement and energy-bounded execution.}
Chinchilla instruments ordinary C code with checkpoints and dynamically suppresses unnecessary ones, improving programmability and adapting persistence frequency~\cite{maeng2018chinchilla}. It already establishes that possible checkpoint sites need not all cause saves; it checkpoints general program state, whereas SLICE saves only the live inference state that its dataflow defines at a work-unit boundary. RockClimb uses statically bounded regions and energy checks to avoid failures inside admitted regions~\cite{choi2022rockclimb}. This reduces rollback costs under its energy assumptions, while making region sizing and admission part of the execution contract. SLICE instead permits replay from a previously committed snapshot and still requires enough energy to make and preserve progress.

\noindent \textbf{Data dependencies and runtime selection.}
Julienning uses explicit kernel dependencies to partition computations into energy-bounded bursts while minimizing retention and activation costs~\cite{gomez2022julienning}. Its strength is joint consideration of execution and preserved data; it depends on a kernel/dependency specification and bounded execution costs. Circadia exploits CNN control and dataflow to place checkpoints and study finer decomposition~\cite{circadia,rodet2026circadia}. It is close to SLICE in selective state preservation and granularity; SLICE differs in leaving the decision of when to save to the application and in keeping persistence out of the kernels, which lets it run on non-FRAM memories. \cmmnt{It is a close comparison for both selective state preservation and granularity, so these features alone cannot distinguish SLICE.}

MII selects checkpoint mechanisms per layer using profiling, then adapts scheduling and mechanism choices to observed energy conditions~\cite{zhang2024mii}. DynBal reconfigures inference to balance data reuse against recovery refetch costs~\cite{yen2023dynbal}. 
Recent studies also address dynamic inference consistency, timing-constrained execution, and
sparsity-aware acceleration~\cite{catch,timing,skip}.
These adaptive policies are complementary to SLICE: because SLICE exposes when and how much state is saved, such a policy could drive its save calls without modifying the kernels. \cmmnt{These approaches provide adaptation that SLICE's fixed OS/IS builds and example voltage policy do not implement. Their profiling, selection, and reconfiguration costs are part of their respective trade-offs, not evidence that a fixed configuration is preferable.}

\subsection{SLICE's Approach}
\label{subsec:approach}
    Embedded inference frameworks prioritize efficient execution, while continuously persisting frameworks couple recoverability with computational progress, incurring NVM traffic proportional to the work. On-demand checkpointing, selective state preservation, and adaptive execution each appear in prior work. SLICE's contribution is to combine an efficient resumable inference engine, live state derived from the dataflow, application-controlled persistence, and portable hardware backends behind one inference interface. It does so by separating three decisions that existing frameworks make together: where computation can stop, what must be preserved there, and when the application preserves it. Because a stop point need not be a recovery point, the engine only computes and exposes work-unit boundaries, and a separate library saves the live state at a boundary when the application calls it. This separation has three consequences that the rest of the paper quantifies. The engine's kernels do arithmetic and data movement rather than maintaining recoverable state, and together with compact int8 storage and static memory allocation this supports efficient execution and larger models (\cref{sec:eval-performance}). When activations stay in SRAM, NVM writes scale with the number of checkpoints rather than with the work (\cref{subsec:endurance,sec:eval-intermittency}). The platform-specific code reduces to an NVM backend and optional kernels, so SLICE can be ported to a microcontroller with sufficient memory, compatible arithmetic, and an NVM backend that meets its persistence contract; we use an FRAM and an MRAM microcontroller as examples. The cost is the work executed since the last checkpoint, which the application controls through where and how often it saves.

\cmmnt{SLICE's Research Question. The literature establishes continuation, efficient acceleration, selective persistence, and adaptive scheduling. SLICE examines an explicit interface between these concerns: how do dataflow-defined work boundaries and the live state associated with them affect responsiveness and preservation cost when the application controls saves? Its two memory backends and two dataflows provide a concrete basis for studying that question. The proposed integration is useful only to the extent that its costs and benefits are demonstrated; superiority over Lupe or other unmeasured systems is not assumed. The following design section makes the execution and recovery contracts explicit, and the evaluation separates measured behavior from the comparisons still required.}

\section{SLICE Design}
\label{sec:proposed-framework}
\subsection{Framework Overview and Execution Contract}
\label{subsec:overview}
\begin{figure*}[t]
\centering
\resizebox{\textwidth}{!}{
\begin{tikzpicture}[
  >={Latex[length=1.6mm]}, font=\scriptsize,
  every node/.style={inner sep=2pt},
  blk/.style={draw, rounded corners=2pt, align=center, minimum height=9mm},
  hostb/.style={blk, fill=blue!7},
  devb/.style={blk, fill=gray!10},
  memb/.style={blk, fill=orange!14},
  ckb/.style={blk, fill=green!10},
  flow/.style={->, thick},
  lbl/.style={font=\fontsize{6}{7}\selectfont, inner sep=1pt},
  panel/.style={draw=gray!60, dashed, rounded corners=4pt},
  ptitle/.style={font=\scriptsize\bfseries, anchor=north west, text=black!70}
]
\draw[panel] (0,4.42) rectangle (18,6.22);
\node[ptitle] at (0.08,6.20) {Host (offline, once per model)};
\draw[panel] (0,0.02) rectangle (18,4.30);
\node[ptitle] at (0.08,4.28) {Device (MCU, intermittent supply)};

\node[hostb, text width=21mm] (py)  at (1.45,5.24) {\textbf{Python model}\\train + int8 quantize};
\node[hostb, text width=19mm] (exp) at (4.75,5.24) {\textbf{SLICE exporter}\\parse $\cdot$ pack $\cdot$ plan};
\node[hostb, text width=48mm, align=left] (gen) at (9.45,5.24)
  {\textbf{Generated C arrays} (\texttt{model.c/.h})\\[-0.5pt]
   $\bullet$ weights: int8 or packed 2--7\,b; biases\\[-0.5pt]
   $\bullet$ requantization multipliers and shifts\\[-0.5pt]
   $\bullet$ \texttt{k\_layers[]}, buffer plan, \texttt{NN\_LIVE\_MAX}};
\node[hostb, text width=19mm] (cc)  at (13.85,5.24) {\textbf{C compiler}\\+ SLICE runtime\\+ application};
\node[hostb, text width=17mm] (fw)  at (16.80,5.24) {\textbf{Firmware}\\constants in Flash};
\draw[flow] (py)  -- node[lbl, above] {\texttt{.tflite}} (exp);
\draw[flow] (exp) -- (gen);
\draw[flow] (gen) -- (cc);
\draw[flow] (cc)  -- (fw);

\node[devb, text width=19mm] (app)   at (1.35,2.92) {\textbf{Application}\\e.g., camera\\int8 tensor in\\label out};
\node[devb, dashed, text width=17mm] (sense) at (4.35,2.92) {\textbf{Sense $V$}\\3-reading confirm\\+ hysteresis};
\node[devb, dashed, text width=18mm] (sched) at (7.20,2.92) {\textbf{Policy}\\work budget $n$\\(e.g., $B(V)$)};
\node[lbl, anchor=north] at ($(sense.south)+(0,-0.06)$) {example policy (replaceable)};
\node[devb, minimum width=44mm, minimum height=16mm] (eng) at (11.55,2.92) {};
\node[anchor=north] at ($(eng.north)+(0,-0.03)$) {\textbf{Resumable engine:} \texttt{nn\_step(ctx,\,$n$)}};

\def\bx{9.70}\def\by{2.81}\def\bh{0.28}
\fill[gray!45] (\bx,\by) rectangle (11.62,\by+\bh);
\foreach \x in {9.77,9.84,...,13.36} \draw[gray!75, very thin] (\x,\by) -- (\x,\by+\bh);
\draw[thick] (\bx,\by) rectangle (13.40,\by+\bh);
\foreach \x in {10.65,11.15,11.95,12.40,12.80,13.15} \draw[thick] (\x,\by) -- (\x,\by+\bh);
\foreach \lx/\nm in {10.175/conv,10.90/pool,11.55/conv,12.175/pool,12.60/fc,12.975/fc,13.275/fc}
  \node[font=\tiny, inner sep=0pt, anchor=south] at (\lx,\by+\bh+0.03) {\nm};
\fill (11.62,\by-0.02) -- ++(-0.09,-0.16) -- ++(0.18,0) -- cycle;
\node[font=\tiny, anchor=west, inner sep=0pt] at (11.75,\by-0.12) {cursor (layer, unit)};
\node[font=\tiny, anchor=north, align=center, inner sep=0pt] at (11.55,\by-0.30)
  {each tick: a stop point $\cdot$ SIMD / LEA run inside a unit};

\node[memb, text width=30mm] (sram) at (16.20,2.92)
  {\textbf{SRAM:} \texttt{nn\_ctx\_t}\\cursor (layer, unit)\\ping-pong activations\\int32 accumulator band};

\draw[flow] (app)   -- node[lbl, above] {job} (sense);
\draw[flow] (sense) -- node[lbl, above] {$V$} (sched);
\draw[flow] (sched) -- node[lbl, above] {$n>0$} (eng);
\draw[<->, thick] (eng) -- node[lbl, above] {state} (sram);
\draw[flow, dashed] ($(eng.north west)+(0.45,0)$) -- ++(0,0.28) -| node[lbl, above, pos=0.25] {after $\le n$ units: return to policy} ($(sense.north east)+(-0.35,0)$);
\draw[flow] (fw.south) |- node[lbl, above, pos=0.75] {constants} ($(eng.north east)+(-0.45,0.28)$) -- ($(eng.north east)+(-0.45,0)$);

\node[ckb, text width=31mm] (save) at (7.20,0.82)
  {\textbf{Save (on request)}\\\texttt{nn\_live()}: live state only\\payload first, header = commit};
\node[memb, minimum width=42mm, minimum height=13mm] (nvm) at (11.55,0.82) {};
\node[anchor=north] at ($(nvm.north)+(0,-0.02)$) {\textbf{NVM} (MRAM / FRAM), slots A/B};
\foreach \s/\yy in {A/0.76,B/0.36}{
  \node[font=\tiny, inner sep=0pt] at (9.78,\yy+0.13) {\s};
  \draw[fill=gray!55] (9.95,\yy) rectangle (10.40,\yy+0.26);
  \node[font=\tiny, inner sep=0pt, text=white] at (10.175,\yy+0.13) {hdr};
  \draw[fill=white] (10.40,\yy) rectangle (11.15,\yy+0.26);
  \node[font=\tiny, inner sep=0pt] at (10.775,\yy+0.13) {input};
  \draw[fill=white] (11.15,\yy) rectangle (12.10,\yy+0.26);
  \node[font=\tiny, inner sep=0pt] at (11.625,\yy+0.13) {outputs};
  \draw[fill=white] (12.10,\yy) rectangle (13.30,\yy+0.26);
  \node[font=\tiny, inner sep=0pt] at (12.70,\yy+0.13) {partial sums};
}
\node[ckb, text width=30mm] (rest) at (16.20,0.82)
  {\textbf{Restore on reboot}\\newest valid slot\\(cursor and CRC check)};

\draw[flow] (sched) -- node[lbl, right, align=left] {save requested:\\at a unit boundary} (save);
\draw[flow] (save) -- (nvm);
\draw[flow] (nvm)  -- node[lbl, below] {boot} (rest);
\draw[flow] (rest) -- node[lbl, right, align=left] {resume at\\saved cursor} (sram);
\draw[fill=yellow!80!orange, draw=black, line join=round]
  (14.20,1.40) -- (14.05,1.14) -- (14.15,1.14) -- (14.03,0.92) -- (14.27,1.20) -- (14.17,1.20) -- (14.30,1.40) -- cycle;
\node[lbl, anchor=south] at (14.15,1.42) {power loss};
\node[draw=gray!70, dashed, rounded corners=2pt, align=left, text width=44mm, font=\fontsize{6}{7}\selectfont] at (2.65,0.82)
  {\textbf{Stop unit} (one build option)\\
   OS: one output element; no open partial sums\\
   IS: one input pixel; open rows of partial sums\\
   LeNet: 8,094 (OS) or 2,318 (IS) stop points};
\end{tikzpicture}}
\vspace{-1.5em}
\caption{Overview of SLICE. \emph{Host:} a model trained and quantized in Python is exported once into constant C arrays (weights, requantization parameters, layer descriptors and a static memory plan) and compiled with the runtime and the application. \emph{Device:} the engine advances a (layer, unit) cursor whose every boundary is a stop point. The application calls it with a work budget and, at any stop point, can save the live state into one of two alternating NVM slots, payload first and header last. After a power loss, restore accepts the newest valid slot and execution resumes from its cursor. Dashed boxes show the example voltage-driven policy of the camera prototype; OS/IS: output-/input-stationary dataflow.}
\label{fig:overview} \vspace{-2em}
\end{figure*}
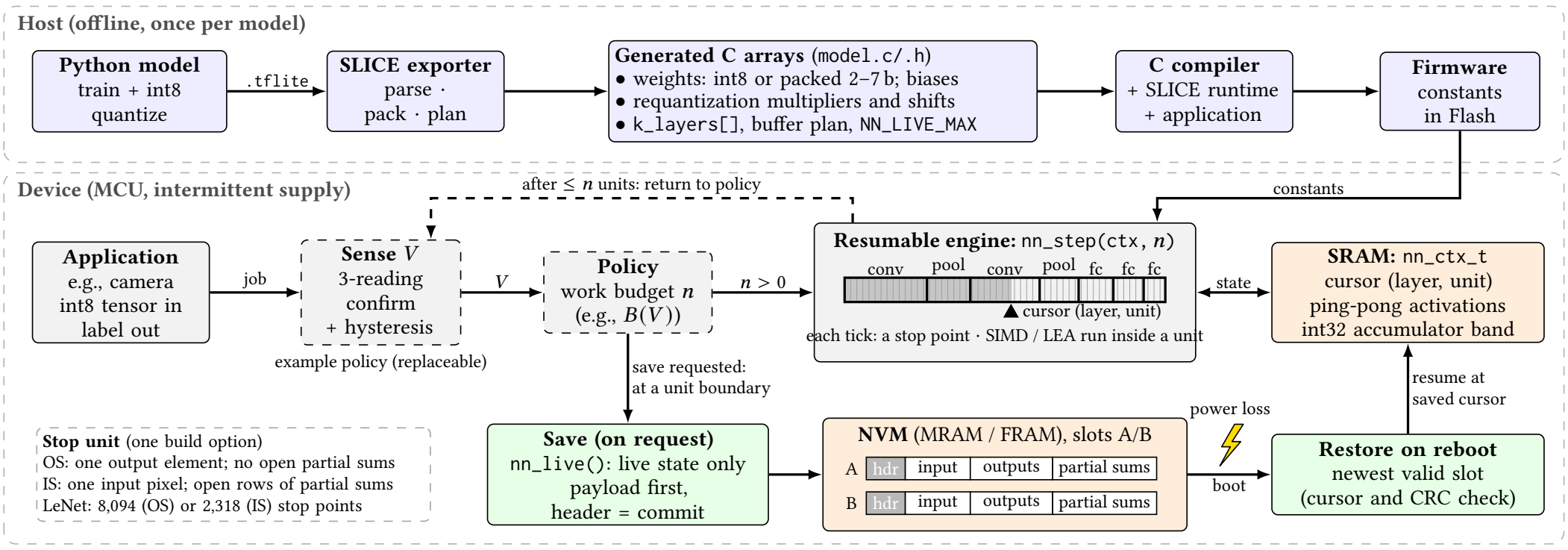

\Cref{fig:overview} shows SLICE. On the host, the exporter converts a quantized TFLite model into a static representation: model parameters, layer descriptors, and a memory plan. On the device, the application drives inference through a work budget, while the engine maintains an explicit cursor and exposes coherent stop points. The application independently requests state preservation at these points, according to available energy or other application needs. After power returns, the checkpoint library restores the newest valid state and the engine resumes from the saved cursor. Platform-specific arithmetic and NVM operations are confined to kernels and backends, so the same engine serves both uninterrupted and intermittent execution.

SLICE operates on quantized models constructed from its supported operators, including non-sequential models whose branches rejoin through a residual addition, such as ResNet-8. A \emph{unit} is a computation that completes before the engine exposes a coherent boundary. A \emph{stop point} is such a boundary in the current working state. A \emph{recovery point} is a stop point whose required state has been successfully committed to NVM. Pausing in SRAM and committing to NVM are therefore distinct operations: reaching a stop point never triggers persistence by itself.

For a cursor $p=(\ell,u)$, let $L(p)$ denote the values required to execute the remaining units: live inputs, completed outputs, and unfinished accumulators. The checkpoint contract is to preserve $p$ and a sufficient representation of $L(p)$. Given the same input and model, resuming from this state must produce the same output as uninterrupted execution. This contract assumes deterministic supported arithmetic, successful restoration, and application handling of external effects. \cmmnt{It does not by itself provide exactly-once sensor acquisition, radio transmission, or output delivery.}

\subsection{Model Deployment and Memory Management}
\label{subsec:exporter}
The exporter reads a quantized \code{.tflite} model and emits constant C arrays for weights, biases, fixed-point requantization multipliers and shifts, and typed layer descriptors. The layer table records operator geometry, activation buffers, and weight format. Statically sized buffers (two for sequential models, and more as needed for non-sequential ones) hold activations, while \code{NN\_LIVE\_MAX} bounds checkpoint payload capacity. The device does not parse a model file or allocate inference state dynamically. For non-sequential models, the exporter assigns every tensor to one of a small
set of statically sized buffers (three for ResNet-8), and the engine's admission
check rejects any plan in which a layer overwrites a buffer whose tensor is
still needed, so a residual tensor stays in place until the addition that
consumes it. At any cursor, $L(p)$ includes every such retained tensor in full,
so a checkpoint taken inside a residual branch preserves the skip tensor
together with the branch's live input and completed outputs.



Supported operators are convolution with square or rectangular kernels, padding, and stride; depthwise and pointwise convolution; non-overlapping average pooling; $2\times2$ max pooling; dense layers with optional fused ReLU; and element-wise residual addition.
 Activations are per-tensor int8 with arbitrary zero points~\cite{quantization}. Weights use a zero point of zero and per-tensor or per-output-channel scales, with int32 biases and accumulation. The exporter checks arithmetic bounds to reject configurations that could overflow their int32 sums or requantization operations. On the MSP430, the PC runs the engine's configuration checks once and writes the results into a sealed table; at boot, the board instead checks a CRC over the configuration table and the model data, refusing to run on a mismatch, and reads its runtime values, including each layer's kernel selection, from the table. \cmmnt{Operator support is checked by assertions rather than a complete semantic validator.}

\cmmnt{Selected weight arrays may be requantized and packed at 2--7 bits. This changes the deployed model and must be evaluated against its own integer reference. It does not establish equality with the original int8 model. Checkpoint-state packing, described below, is a separate lossless representation choice.}

\subsection{Efficient Resumable Inference Engine}
\label{subsec:engine}
The engine context stores activation buffers, an int32 accumulator band, and the explicit cursor. A call \code{nn\_step(ctx, n)} executes at most $n$ units, may cross layer boundaries, and returns at a coherent boundary or at completion. This is an application-visible return boundary; it does not automatically publish progress to NVM. The next call continues from the cursor. On the MSP430, the board reads each layer's kernel selection from the sealed table before stepping begins.

\textbf{Hardware acceleration.} \cmmnt{Acceleration and storage precision.}
On Apollo4, eligible int8-weight convolution and dense layers use SIMD lanes and paired DSP multiply-accumulates. On MSP430FR5994, eligible dot products use LEA, with TI DSPLib supporting longer dot products and fallback operation~\cite{tidsplib}. Bias, requantization, and clamping remain on the CPU. Accelerator calls finish within a work unit, and accelerator scratch space is rebuilt rather than checkpointed.

\cmmnt{The evaluated low-bit path decodes signed packed weights on the scalar CPU path. A separate prototype decodes bounded tiles into Q15 operands for LEA. This prototype retains CPU decoding and rebuilds temporary tiles for each work call. Neither weight format changes the logical boundary definition, but both affect unit duration; equal numbers of units do not imply equal response times.}

\textbf{Efficiency without mandatory persistence.} Several design choices keep the engine efficient whether or not the application requests checkpoints. The model is compiled into constant arrays with a static memory plan, so the device neither parses a model nor allocates memory at run time. On the Apollo4, \code{nn\_begin()} selects and caches each layer's kernel at job start, and on the MSP430 the sealed table supplies the choice, so stepping does not repeat operator dispatch. Arithmetic uses int8 operands with int32 accumulation, and eligible dot products run on the LEA or on SIMD lanes. The kernels perform no persistence operations: they compute, and progress is published only when the application saves. Finally, a work call executes up to $n$ units, so a larger budget amortizes call overhead; with eight units per call, OS LeNet runs within 1.37$\times$ of its whole-inference time (\cref{subsec:dataflow}). On the MSP430, the LEA runs eligible convolution and dense dot products on widened 16-bit operands; the CPU runs one ResNet-8 convolution whose dot products exceed the LEA's 512-word tile. Instead of per-output gathering, work calls widen each position's input patch once for output-channel reuse when patch and filters fit in LEA memory, a disposable, never-checkpointed cache rebuilt every kernel call. DMA can stage offset int8 weight copies there, avoiding CPU sign-extension; the evaluated builds use this in DS-CNN's pointwise layers and LeNet. Direct LEA command issue and polling can bypass the vendor library's per-call parameter checks and interrupt, except for longer dot products and the ResNet-8 build. Requantization uses the hardware multiplier.  


\subsection{Dataflow-Aware Live-State Checkpointing}
\label{subsec:checkpointing}
Beyond optimizing data reuse~\cite{eyeriss}, dataflow determines the live state required for
intermittent recovery.

\noindent \textbf{Output-stationary execution.}
An OS unit computes one complete output element. At its boundary no partial sum remains open. Inputs needed by later outputs and completed outputs remain live. This organization can offer small units and avoid accumulator state in checkpoints, although it may retain inputs longer.

\noindent \textbf{Input-stationary execution.}
An IS convolution or pooling unit consumes one input pixel across its channels and updates the dependent outputs. Consumed inputs can be released, while unfinished outputs remain live. A $k_h\times k_w$ convolution maintains a band of $k_h$ output rows; non-overlapping pooling keeps one. Dense layers compute one neuron per unit in both dataflows. For LeNet, OS exposes 8,094 boundaries and IS exposes 2,318. The widest IS band contains $5\times28\times6=840$ int32 partial sums, occupying 3,360~B.

\begin{figure}[t]
\centering
\begin{tikzpicture}[x=0.32cm, y=0.32cm, >={Latex[length=1.4mm]},
  every node/.style={font=\scriptsize, inner sep=1pt},
  cell/.style={draw=black!60, line width=0.3pt},
  live/.style={cell, fill=blue!15},
  rel/.style={cell, densely dashed, fill=white},
  done/.style={cell, fill=gray!55},
  psum/.style={cell, fill=orange!40},
  todo/.style={cell, fill=white},
  key/.style={minimum size=2.1mm, inner sep=0pt},
  panel/.style={draw=gray!60, dashed, rounded corners=3pt},
  ptitle/.style={font=\scriptsize\bfseries, anchor=north west, text=black!75}]
\draw[panel] (-0.6,-1.45) rectangle (11.8,5.45);
\node[ptitle] at (-0.5,5.4) {OS: one output per unit};
\foreach \x in {0.4,1.4,2.4,3.4}{\foreach \y in {0,1,2}{\draw[live] (\x,\y) rectangle ++(0.85,0.85);}\draw[rel] (\x,3) rectangle ++(0.85,0.85);}
\foreach \x in {7,...,10}{\foreach \y in {0,1}{\draw[todo] (\x,\y) rectangle ++(0.85,0.85);}}
\foreach \x in {7,...,10}{\foreach \y in {2,3}{\draw[done] (\x,\y) rectangle ++(0.85,0.85);}}
\foreach \x in {7,8}{\draw[done] (\x,1) rectangle ++(0.85,0.85);}
\draw[->, thick] (4.6,1.93) -- (6.6,1.93);
\node at (2.33,-0.75) {Inputs};
\node at (8.93,-0.75) {Outputs};
\draw[panel] (12.4,-1.45) rectangle (24.8,5.45);
\node[ptitle] at (12.5,5.4) {IS: one input pixel per unit};
\foreach \x in {13.4,14.4,15.4,16.4}{\foreach \y in {0,1,2}{\draw[live] (\x,\y) rectangle ++(0.85,0.85);}}
\foreach \x in {13.4,14.4,15.4,16.4}{\draw[rel] (\x,3) rectangle ++(0.85,0.85);}
\foreach \x in {13.4,14.4}{\draw[rel] (\x,2) rectangle ++(0.85,0.85);}
\foreach \x in {20,...,23}{\draw[todo] (\x,0) rectangle ++(0.85,0.85);}
\foreach \x in {20,...,23}{\foreach \y in {1,2}{\draw[psum] (\x,\y) rectangle ++(0.85,0.85);}}
\foreach \x in {20,...,23}{\draw[done] (\x,3) rectangle ++(0.85,0.85);}
\draw[->, thick] (17.6,1.93) -- (19.6,1.93);
\node at (15.33,-0.75) {Inputs};
\node at (21.93,-0.75) {Outputs};
\node[key, live, anchor=west] (k1) at (-0.5,-2.6) {};
\node[anchor=west] (t1) at ([xshift=1pt]k1.east) {live input};
\node[key, rel,  anchor=west] (k2) at ([xshift=7pt]t1.east) {};
\node[anchor=west] (t2) at ([xshift=1pt]k2.east) {released input};
\node[key, done, anchor=west] (k3) at ([xshift=7pt]t2.east) {};
\node[anchor=west] (t3) at ([xshift=1pt]k3.east) {completed output};
\node[key, psum, anchor=west] (k4) at ([xshift=7pt]t3.east) {};
\node[anchor=west] (t4) at ([xshift=1pt]k4.east) {partial sum};
\end{tikzpicture}
\caption{Live state at an OS and an IS work-unit boundary. OS: no partial sum is open; input rows that no later output needs are released, while the remaining rows stay live. IS: consumed inputs are released, while a band of output rows holds unfinished partial sums. White output cells are not yet computed. Consumed inputs can be dropped only when no later operator needs them.}
\label{fig:livestate}
\vspace{-1.5em}
\end{figure}
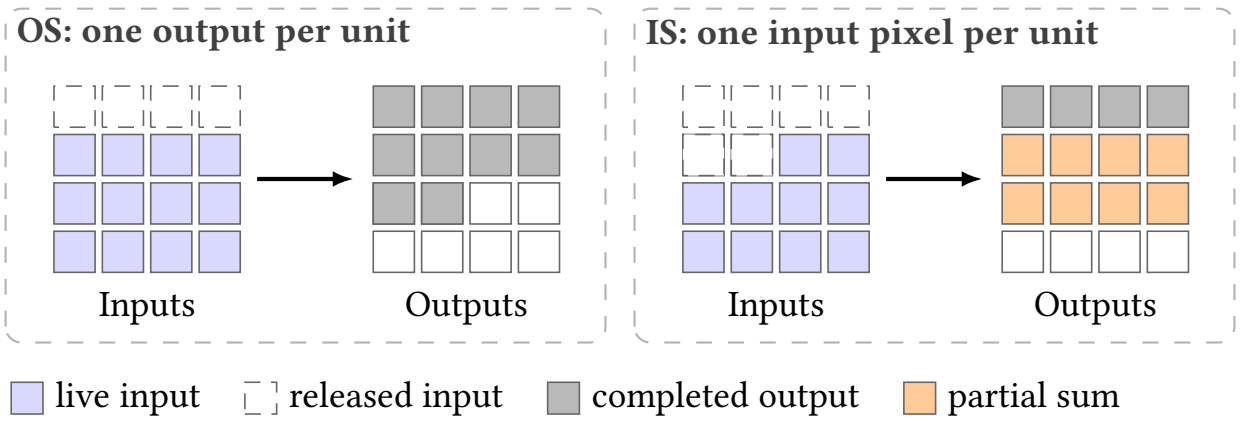

At a coherent cursor, \code{nn\_live()} derives the live inputs, completed outputs, and unfinished accumulators from the descriptors and progress position. IS convolution and pooling retain a suffix of the input after consumed pixels are released. Dense layers retain their input while remaining neurons still require it. The record size depends on execution position and dataflow, not simply on total model size. Unlike incremental logging of each completed update, a requested snapshot preserves a sufficient live-state version for the chosen cursor. This lets the application defer persistence but can increase the bytes copied at a save and the NVM capacity reserved for recovery. In OS, every completed boundary leaves no open accumulator; in IS, completed outputs and unfinished accumulators coexist. A residual tensor needed by a later addition stays live until its last consumer. \Cref{fig:livestate} illustrates the two cases.

Optional lossless packing stores touched partial sums at widths derived from offline bounds on weights and input ranges. Untouched values are reconstructed from their biases. A value outside its admitted range causes the save to fail rather than be truncated. If $S(p)$ is the serialized payload size and the header is 16~B, the exporter reserves each slot for
\begin{equation}
S_{\max}=16+\max_{p\in\mathcal P}S(p),
\end{equation}
where $\mathcal P$ is the set of supported boundaries. Two slots require at least $2S_{\max}$ bytes before backend alignment or other storage overhead. This capacity must be distinguished from the bytes written by one save.

Records alternate between slots. A save writes the payload, then a 16~B header (magic, sequence number, cursor, CRC). For snapshot-based persistence, alternating slots preserve the previous committed state if a save is interrupted, subject to the backend's commit guarantees. The CRC-32 covers the payload; header fields are unhashed, but restore validates the saved cursor, deriving every span length from it before checking the CRC. On FRAM, only 16-bit writes are atomic: the backend first revokes the reused slot's 16-bit commit token, writes and reads back the payload, header, and an envelope whose CRC covers both, and publishes the slot by writing the token last. On MRAM, writes are blocking program operations, and recovery correctness assumes failure-atomic
programming of the 16-byte commit header. Sequence numbers are 32 bits; the FRAM backend resets them per job and refuses saves rather than wrapping. The LeNet builds and camera prototype use this save path, whereas the VGG-style CNN and ResNet-8 images on the MSP430 keep live state in place in FRAM and save a small record (cursor and CRC digest over every live span) twice; a torn record is never accepted, but without an older record, an interruption that tears it restarts the job from its input.

\cmmnt{The described protocol writes the payload before a header containing a magic value, sequence number, cursor, and CRC. Its power-failure atomicity is conditional on persistence ordering and an atomic publication operation supplied by the backend. The required contract is that an interrupted save leaves a recoverable previous version or publishes a complete new version, including during slot reuse. Lupe provides a useful reference by explicitly identifying its atomic control-variable write and ordered installation protocol~\cite{xiang2025lupe}. SLICE's 16~B header must not be assumed to have that single-write property. The experiments below establish observed recovery behavior, while platform-specific publication and torn-write semantics remain to be documented.}

Restore validates candidate records and selects the newest valid sequence, falling back to the older record or reporting that no state is available. In the MSP430 builds, configuration-dependent CRC seeding rejects records written by a different model or build, as well as corrupted records\cmmnt{, but a CRC is not authentication or a collision-free compatibility proof}. After restoration, replay starts from the saved values, so replayed contributions are not added to already-updated partial sums. The backend interface provides initialization, reads, and writes for Apollo4 MRAM and MSP430 FRAM. \cmmnt{On FRAM, in-place persistent activations do not remove the need for a consistent saved version; the current design copies live values into a slot.}

\subsection{Application Control and Recovery Guarantees}
\label{subsec:interface}
The application admits a job, requests a bounded amount of work, saves at a returned boundary when needed, and restores after reset. \Cref{lst:api} shows a complete intermittent inference loop. Apart from initializing the slots at boot and retiring the record when the job completes, its persistence consists of one restore call at boot and one save call wherever the application's policy decides to preserve progress; the application supplies that policy and enough energy reserve to complete a save (\cref{eq:reserve}). A powered pause can resume from working memory without an NVM read.

\begin{lstlisting}[language=C++, float=t, caption={A complete intermittent inference loop with SLICE. The kernels perform no persistence operations; persistence writes occur only when the application asks for them: saves requested by application policy, retiring the record at job end, and invalidating a rejected record on restore.}, label=lst:api, basicstyle=\ttfamily\scriptsize, numbers=left, numberstyle=\tiny, xleftmargin=1.8em, frame=tb, columns=fullflexible, keepspaces=true, commentstyle=\color{blue!60!black}\itshape]
nn_ctx_t ctx;                 // cursor + buffers
ckpt_init();                  // scan both NVM slots
if (ckpt_restore(&ctx) != NN_RESTORED)
    nn_begin(&ctx, input);    // else: new job
int rc;
while ((rc = nn_step(&ctx, pp_chunk_units()))
       == NN_MORE)            // <= n work units
    if (pp_should_checkpoint()) // app policy
        ckpt_save(&ctx);      // live state -> NVM
if (rc == NN_DONE)            // job complete
    { emit(nn_argmax(&ctx)); ckpt_clear(); }
\end{lstlisting}

A reset instead resumes from the latest valid checkpoint, replaying subsequent work. A policy may request saves based on voltage, elapsed time, or an application event. \cmmnt{A policy that never saves provides no recovery progress beyond its initial state.}

The time from a save request to a committed record is bounded by the detection delay, the remaining units of the current work call, at most $n$, and one complete save. If a voltage interrupt sets a flag that is checked at every unit boundary, as in the camera prototype of \cref{sec:eval-camera}, only the current unit remains before the save.
\cmmnt{For a work budget of $n$ units, a conservative response bound is
\begin{equation}
t_{\mathrm{commit}}\leq d_{\mathrm{detect}}+H+n u_{\max}+t_{\mathrm{save,max}},
\label{eq:response}
\end{equation}
where $d_{\mathrm{detect}}$ bounds sensing and confirmation delay, $H$ bounds call, transition, and scheduling overhead, $u_{\max}$ bounds unit duration, and $t_{\mathrm{save,max}}$ bounds a complete save. These terms must include preemption and platform effects. A flag set by a voltage interrupt and inspected at every unit boundary, as in the camera prototype of \cref{sec:eval-camera}, reduces the remaining-work term.}

If no more than $K$ units execute beyond a valid committed record, a failure replays at most $K$ completed units, plus any interrupted unit. A policy that merely requests a save every $K$ units does not establish this bound unless its saves complete successfully. Falling back after corruption to an older checkpoint can repeat more work. Forward progress additionally requires powered intervals long enough to restore, perform useful work, and commit it; arbitrary energy starvation cannot be overcome by the runtime.
For a capacitor of capacitance $C_{\mathrm{cap}}$, a sufficient energy-reserve condition under a conservative no-harvesting interval is
\begin{equation}
\tfrac12 C_{\mathrm{cap}}(V_{\mathrm{stop}}^2-V_{\mathrm{BO}}^2)
\geq E_{\mathrm{detect+work+save}}+E_{\mathrm{margin}}.
\label{eq:reserve}
\end{equation}
All terms must be referenced to the same electrical boundary and include conversion loss and load consumption. \cmmnt{For a small voltage excursion and a bounded reservoir-side power $P$, this reduces approximately to the policy margin $\Delta V\simeq Pt_{\mathrm{wc}}/(C_{\mathrm{cap}}V_{\mathrm{BO}})$. Observed timings can calibrate a policy; they are not verified worst-case bounds.}

\subsection{Platform Portability and Application Integration}
\label{subsec:camera}
\noindent \textbf{Portability.} The backend is the only persistence code that depends on the platform. The exporter, the model representation, the inference interface, the execution cursor, and the checkpoint logic are shared. Porting SLICE to another microcontroller with sufficient memory and compatible arithmetic requires a backend for its NVM that meets the persistence contract above and, optionally, accelerated dot-product kernels. Counted as C lines without comments, preprocessor lines, or test instrumentation, the MRAM backend of the camera firmware has about 70 lines; the FRAM backend's read and write primitives have about 100, plus FRAM-specific write verification and commit logic.


\noindent \textbf{Application integration.} A $32\times32$ phototransistor array illustrates how acquisition connects to the runtime. Each acquisition call completes one pixel, providing 1,024 boundaries. Filtering, binarization, orientation correction, and int8 conversion currently execute as one indivisible preprocessing step, followed by a seven-layer LeNet-style network. \cmmnt{Consequently, fine-grained acquisition and inference do not yet make every pipeline phase resumable.}

The example policy, modeled on BISen~\cite{bisen}, gates work on the reservoir voltage: work starts or resumes above a start threshold, stops at the next unit boundary below a stop threshold while SRAM is retained, and checkpoints any unsaved progress below a lower save threshold. Readings are confirmed before acting, unchanged progress is not saved again, and a completion record prevents a finished job from being repeated when power returns. We extend the policy so that the pixel cursor and partial frame are saved with the checkpoint, letting one acquisition span several outages. \Cref{sec:eval-camera} evaluates this pipeline under real power failures.

\section{Evaluation}
\label{sec:eval}
The evaluation has four parts. \Cref{sec:eval-performance} measures the performance of the inference engine itself, its model capacity and speed, against existing systems. \Cref{sec:eval-intermittency} compares how much each complete implementation writes to NVM, independently of SLICE's save policy, and what that means for NVM lifetime. \Cref{subsec:dataflow} characterizes SLICE's checkpoints: how the two dataflows trade checkpoint granularity against size, and what a save and a restore cost. \Cref{sec:eval-validation} validates the complete system: numerical agreement, recovery from every stop point and from interrupted saves, and a camera pipeline that runs across real power failures.

\begin{table*}[t]
\centering
\caption{Inference latency (ms) of the complete frameworks on the MSP430FR5994 under constant power. Every intermittent framework runs with its support for intermittent execution built in; SLICE runs with its checkpoint library linked and its voltage monitor active, and no save occurs. TFLM has no support for intermittent execution. \textbf{Bold}: fastest. \textit{no fit} (+$x$): the \texttt{-O2} image does not link and overflows that engine's FRAM layout by $x$~KB ($x$ = bytes/1,024). Table~\ref{tab:eval-fit} gives the largest VGG-style CNN that each engine links.}
\label{tab:eval-speed}
\footnotesize
\setlength{\tabcolsep}{6pt}
\renewcommand{\arraystretch}{1.12}
\begin{tabular}{@{}lr>{\columncolor{blue!6}}rrrrr@{}}
\toprule
Model & Weights & SLICE & Lupe$^{a}$ & HAWAII & TAILS & TFLM$^{b}$ \\
\midrule
LeNet & 61,470 & \textbf{322.22} & 372.47 & 393.36 & 1,245.5 & 4,598.3 \\
VGG-style, $D=64$ & 71,176 & \textbf{2,264.92} & 3,237.37 & 3,868.22$^{c}$ & \nofit{4.9} & 13,341.90 \\
VGG-style, $D=110$ & 164,924 & \textbf{3,491.05} & \nofit{164.4} & \nofit{155.8} & \nofit{188.2} & \nofit{16.5} \\
DS-CNN (KWS)$^{d}$ & 22,016 & \textbf{4,194.55} & 19,194.47 & n/a$^{e}$ & n/a$^{f}$ & 30,421.49 \\
ResNet-8 & 77,360 & \textbf{20,002.57} & \nofit{85.6} & \nofit{59.6} & \nofit{93.9} & \nofit{19.6} \\
\bottomrule
\end{tabular}
\par\smallskip
\raggedright\scriptsize
$^{a}$Lupe's released default configuration, with checkpointing enabled and without on-board layer calibration.
$^{b}$Portable reference kernels on the CPU; this port does not use the LEA.
$^{c}$HAWAII's outputs collapse to zero on this model (\cref{sec:eval-setup}); this is execution latency only, assuming data-independent LEA timing.
$^{d}$Synthetic inputs; TFLM's timed span includes its final softmax, estimated at most 1.7\%. $^{e}$ Under HAWAII's standard 16-bit fixed-point conversion, all DS-CNN outputs are zero (PC, analytical evaluation), so it was not ported. $^{f}$ Under the released Q10.5 format, DS-CNN accuracy collapses.
\vspace{-3em}
\end{table*}

\subsection{Setup and Compatibility}\label{sec:eval-setup}

\noindent \textbf{Platforms.} SLICE itself is platform-independent; we evaluate it on two representative microcontrollers, one FRAM-based and one MRAM-based, and on a host harness. Except for the Apollo4 engine comparison, performance under constant power (\cref{sec:eval-performance}) is measured on a TI MSP430FR5994 LaunchPad, whose microcontroller has 256\,KB of FRAM, 8\,KB of SRAM, and the LEA vector accelerator, running at 16\,MHz. All on-board systems are compiled with \texttt{msp430-gcc -O2}. Inference time is measured with an on-chip timer at a nominal, uncalibrated 2\,MHz, and SLICE's outputs are checked over UART against a PC reference. The intermittency study (\cref{sec:eval-intermittency}) runs every system on a common host harness, described below, and converts its counts to MSP430FR5994 costs using the datasheet. The camera prototype (\cref{sec:eval-camera}) runs on an Ambiq Apollo4~Plus evaluation board at 192\,MHz, supplied through a reservoir capacitor and a DC--DC converter by a function generator that replays a harvesting profile; its setup is described with the experiment. The dataflow measurements (\cref{subsec:dataflow}) and the board reset campaigns (\cref{sec:eval-correctness}) also use this board, under bench power.

\noindent \textbf{Evaluation conditions.} We use three conditions and do not mix their results. First, \emph{inference-engine execution under constant power} times the engines alone (the Apollo4 comparison with TFLM in \cref{sec:eval-performance} and the dataflow measurements in \cref{subsec:dataflow}). Second, \emph{complete-framework execution under constant power} times each framework with its support for intermittent execution in place but without power failures (Table~\ref{tab:eval-speed}). Third, \emph{intermittent execution} runs under injected failures on the host harness (\cref{sec:eval-intermittency}) or under physical power failures on the Apollo4 (\cref{sec:eval-camera}). The host harness counts executed work and NVM stores; it does not measure latency or device energy.

\noindent \textbf{Systems.} We compare SLICE with five inference systems, each built from its released source at a pinned commit. SONIC and TAILS~\cite{gobieski2019sonic} are runtimes of intermittent-safe DNN kernels; SONIC executes on the CPU, and TAILS moves the kernels onto the LEA and DMA. HAWAII~\cite{kang2020hawaii} is an accelerator framework that preserves the footprints of LEA sub-operations. Lupe~\cite{xiang2025lupe} is a compiler that generates an intermittent-safe program for a given model. TFLM~\cite{David2021TFLMProceedings} has no intermittent support of its own: on the board we run its portable reference kernels under constant power, and in the intermittency study we run it through SunSift's intermittent port~\cite{sunsift}, which persists layer outputs at layer boundaries; we label this configuration TFLM+SunSift. The baselines build persistence into their kernels or generated code, so every step of execution also maintains recoverable state. SLICE separates the two: its engine only computes and exposes work-unit boundaries, and its checkpoint library persists state when the application requests it. Every SLICE build includes its checkpoint layer. We evaluate the output-stationary build except in the dataflow comparison; on the MSP430 it checkpoints to FRAM, and on the Apollo4 it uses the SIMD kernels and checkpoints to the board's on-chip NVM.

\noindent \textbf{Workloads.} The constant-power experiments use the models of Table~\ref{tab:eval-speed}. LeNet~\cite{lecun1998mnist} classifies MNIST~\cite{mnist}. The MLPerf Tiny reference DS-CNN~\cite{mlperftiny} performs keyword spotting with 22,016 weights; SLICE and TFLM use the same int8 weights. We use 20 built-in synthetic inputs. The MLPerf Tiny ResNet-8~\cite{mlperftiny} is a non-sequential network with residual connections for CIFAR-10 image classification~\cite{krizhevsky2009cifar}, with 77,360 weights and one built-in picture. The VGG-style CNN is a family of Fashion-MNIST~\cite{xiao2017fashionmnist} classifiers with a $32\times32$ one-channel input and eight layers: five $3\times3$ convolutions, two $2\times2$ average pools, and one dense layer. The last two convolutions have $D$ output channels, so one number sets the size: a member has $4{,}104+472D+9D^2$ weights, and one step of $D$ changes the size by 1.5 to 2.3\% at the sizes compared here. SLICE and TFLM store the weights as unpacked 8-bit integers; the other engines use their own 16-bit formats. The 164,924-weight member ($D=110$) reaches 90.58\% on its test set.

\noindent \textbf{Host workloads.} The intermittency study uses two synthetic CNNs built only from valid, stride-one convolutions and fully connected layers, which every system runs in the harness without substituting operators: cnn6 ($1\times16\times16$ input, four convolutions and two dense layers, 0.32\,M MACs) and cnn8 ($3\times22\times22$ input, six convolutions and two dense layers, 5.5\,M MACs). The systems share each network's layer shapes but use their own numeric formats and weight generators.

\noindent \textbf{Baseline changes.} Baselines are modified only where required to build, run, or compute our models correctly on the MSP430FR5994; TAILS and SONIC run with our port's fixes. \textit{TFLM:} Because TFLM lacks LEA accelerator kernels, our constant-power port executes its portable reference kernels on the CPU; this is not the intermittent port used in the intermittency study. TFLM assumes a 32-bit \texttt{int}, whereas \texttt{int} is 16 bits on the MSP430; our port patches 11 width assumptions required for LeNet. On the VGG-style CNN, weight tensors exceeding 32,767 elements overflow TFLM's 16-bit signed tensor-offset functions, causing kernels to read incorrect weights; widening those two offset functions to 32-bit integers fixes the bug and adds 1,968~B of code. \textit{HAWAII:} LeNet runs unmodified as released. On the VGG-style CNN, the first layer requires 1,924 words of accelerator memory, exceeding the 1,848 words available; we split this layer into 16 entries in HAWAII's model table (two row bands per output channel across eight channels) without modifying HAWAII's kernels. Under HAWAII's standard 16-bit fixed-point conversion, the VGG-style CNN's outputs collapse to all zeros (10.00\% test accuracy vs.\ 90.43\% for the floating-point reference of the same $D=64$ model over 10,000 images, measured on a PC), so its VGG-style CNN measurement reflects execution speed only.

\noindent \textbf{Host configuration.} On the host, each system's persistent variables, as declared by its authors, are linked into the harness's NVM section, and MSP430 peripherals are replaced by functional models without timing. We fixed three defects in Lupe's intermittent templates and two in SunSift's save and restore routines, each of which made an interrupted run differ from an uninterrupted one. Lupe selects layer implementations by timing on the board, which the host cannot do, so we fix its choice to the MAC-based implementations, the variant with fewer NVM writes. SunSift saves layer outputs only when warned of a failure; because our failures are unwarned, we invoke its save at every layer boundary.

\noindent \textbf{Energy and endurance model.} We convert host counts into MSP430FR5994 costs using its datasheet. A LEA MAC costs 0.85\,nJ, derived from the datasheet's LEA FIR figure (2.6\,\textmu J for 128 taps over 24 points). One CPU cycle at 16\,MHz and 3\,V costs 369\,pJ. We assume a store takes the four cycles of a register-to-memory instruction, or 0.25\,\textmu s and 1.48\,nJ, and charge SONIC's CPU MACs an estimated 10 cycles each; all other systems, including SLICE, are charged LEA MACs. The estimate accounts only for executed MACs, including recomputation, and NVM stores; we evaluate sensitivity to store costs ranging from one to eight cycles. For endurance, we report write counts per word; as an example of an endurance-limited memory, we use the Apollo4 datasheet's minimum of $10^{5}$ program cycles~\cite{apollo4ds}.

\noindent \textbf{Host harness.} Every system's C/C++ code is compiled for a Linux host, with its persistent data linked into a dedicated section that stands in for FRAM. Compiler instrumentation counts every store to that section: one per store instruction, with memory copies counted per 16-bit word. The harness also keeps a write counter for every 16-bit word, which locates the most frequently written address. For each of the systems, the store count equals the number of 16-bit word writes. To inject a failure, the harness stops execution at a chosen MAC operation without warning, discards all volatile state, and restarts the system, which then resumes from whatever it persisted. An interrupted run is correct if its output equals the same system's uninterrupted output. Because peripherals are modeled without timing, the harness measures stores and work, not latency.

\subsection{Performance: Model Capacity and Inference Speed}
\label{sec:eval-performance}

\begin{table}[t]
\centering
\caption{Largest member of the VGG-style CNN family that links into the 256~KB FRAM under each engine. Lupe fits 77,816 weights in its checkpointed build, or 86,521 with its code-placement option.}
\vspace{-1em}
\label{tab:eval-fit}
\footnotesize
\setlength{\tabcolsep}{6pt}
\renewcommand{\arraystretch}{1.1}
\begin{tabular}{@{}lrrr@{}}
\toprule
Engine & \shortstack{Bytes per\\weight} & \shortstack{Largest model\\(weights)} & \shortstack{SLICE\\advantage} \\
\midrule
SONIC & 2 & 67,964 & 2.43$\times$ \\
TAILS & 2 & 67,964 & 2.43$\times$ \\
Lupe & 2 & 77,816 & 2.12$\times$ \\
HAWAII & 2 & 84,744 & 1.95$\times$ \\
TFLM & 1 & 148,201 &1.11$\times$ \\
\rowcolor{blue!6}SLICE & 1 & \textbf{164,924} & -- \\
\bottomrule
\end{tabular}
\vspace{-1.5em}
\end{table}


\noindent \textbf{Speed.} Table~\ref{tab:eval-speed} compares the complete frameworks under constant power, each with its support for intermittent execution in place. SLICE achieves the lowest latency among the evaluated configurations on every model it runs. Against Lupe's default checkpoint-enabled build, it is 1.16$\times$, 1.43$\times$, and 4.58$\times$ faster on LeNet, the $D=64$ CNN, and DS-CNN; against HAWAII, 1.22$\times$ and 1.71$\times$ faster on LeNet and the $D=64$ CNN; and against TAILS, 3.9$\times$ faster on LeNet, whose sparse execution paths are not exercised by our dense model. TFLM, whose MSP430 port runs its portable reference kernels on the CPU, is 5.9--14.3$\times$ slower than SLICE. On the two largest models, the 164,924-weight VGG-style CNN ($D=110$) and ResNet-8, SLICE is the only engine that links at \texttt{-O2}; it runs them in 3,491.05 and 20,002.57~ms.
\cmmnt{Calibrated Lupe (measured without checkpointing): 224.25, 826.50, and 1,672.40 ms on LeNet, VGG D=64, and DS-CNN.} LeNet and keyword spotting times are means over 20 inputs, VGG-style CNN and ResNet-8 times are for one input, and each engine was timed in its own session on the same board.
Lupe's calibrated checkpoint-disabled build achieves lower latency, but does not provide intermittent execution support in this configuration.

\begin{figure}[t] \centering 
\includegraphics[width=0.6\columnwidth]{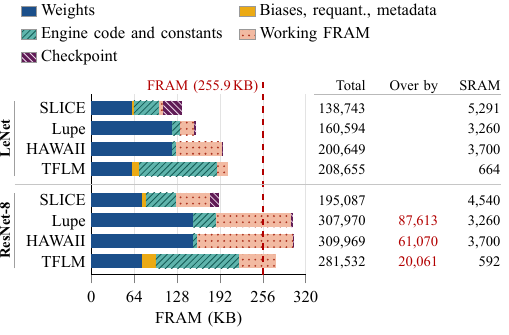} \vspace{-1em}
\caption{LeNet and ResNet-8 memory breakdown on MSP430FR5994. Bars show FRAM needed in KB (1,024~B/KB); columns give Total FRAM, Over by, and working SRAM (including the LEA scratchpad), in bytes. All four engines link LeNet; for ResNet-8, only SLICE links at \texttt{-O2}, the other three rows counted from object-file sizes. Dashed line: available FRAM (262,007~B). ``Over by'' is the overflow each engine's own linker reports for the one region that does not fit (upper FRAM: Lupe, TFLM; lower: HAWAII) and exceeds the overhang past the line because bars compare total need to total FRAM. Only framework and model are counted (no application code, test harness, or test inputs); the stack is not counted. Checkpoint combines support for intermittent execution and checkpoint/log reserve (TFLM has none; Lupe and HAWAII compile intermittence logic into their kernels, counted as engine code). For ResNet-8: Lupe's row is a link-only build with symmetric padding; SLICE keeps saved state in working FRAM, so Checkpoint holds checkpoint code and only a small commit record.} 
\vspace{-1.5em}
\label{fig:memory} 
\end{figure}

\noindent \textbf{Fit.} Table~\ref{tab:eval-fit} gives the largest member of the VGG-style CNN family that fits into FRAM under each engine, using the same family of dense, uncompressed models in each framework's native format. SLICE fits 164,924 weights, 2.1$\times$ the largest checkpointed model of Lupe, 1.9$\times$ that of HAWAII, 2.4$\times$ that of SONIC and TAILS, and 11\% more than TFLM. Two factors contribute. First, SLICE stores weights as int8, whereas the intermittent baselines store 16-bit fixed-point weights; SONIC and TAILS also share FRAM between activations and weights, and their released networks use sparse, compressed layers rather than dense ones. Second, SLICE's engine and checkpoint library are more compact than TFLM's engine, allowing SLICE to fit 11\% more weights than TFLM, which also stores int8 weights. SLICE achieves this even though TFLM's largest-model image is built as a bare inference binary without timing instrumentation or memory reserves, whereas SLICE's image includes the full application, voltage monitor, checkpoint routine, and one test input, while keeping a 1,024~B reserve in each of the two main FRAM regions (with 1,030~B left free in lower FRAM and 2,610~B in upper FRAM's code and data region). \cmmnt{Lupe's checkpointed build fits 77,816 weights (or 86,521 with its code-placement option), HAWAII fits 84,744 with its first layer split, and TFLM fits at most 148,201 weights with our offset fix (or 150,536 unpatched, which produces incorrect outputs at this scale).} HAWAII's limit requires its first layer to be split, and TFLM's requires our offset fix; unpatched, TFLM links 150,536 weights but produces incorrect outputs at this scale.
\Cref{fig:memory} breaks down each engine's FRAM footprint and working SRAM across LeNet, which every engine links, and ResNet-8, which only SLICE links at \texttt{-O2}, separating weights, biases and metadata, engine code, working FRAM, and checkpoint storage. Showing both models side by side separates the benefit of int8 storage from the sizes of the engine, working buffers, and checkpoint reserves.

\noindent \textbf{Apollo4.} On the Apollo4~Plus at 192\,MHz, in a separate benchmark harness that interleaves the engines, SLICE's output-stationary SIMD engine runs a LeNet model in a median of 9.62~ms over 1,000 inferences, compared with 15.16~ms for a TFLM build linked with CMSIS-NN kernels (1.58$\times$; the linked TFLM image contains the CMSIS-NN int8 convolution, fully connected, and pooling kernels and no reference kernels for these operators); both match their integer reference outputs bit-exactly on 100 MNIST test images. Unlike the MSP430 comparison of complete frameworks, this benchmark times the inference engines alone, and it compares SLICE with a TFLM build that uses optimized Arm kernels. The other Apollo4 LeNet times in this paper (\cref{subsec:dataflow,sec:eval-camera}) were measured under other conditions and are not directly comparable.

\subsection{NVM Writes and Endurance}
\label{sec:eval-intermittency}
This section compares how much each framework writes to NVM and how much work it repeats after a power failure. The baselines' NVM traffic is fixed by their implementations: they write progress throughout every inference, whether or not power fails. SLICE's traffic is set by the application, which decides how often to save. For an execution with $K$ successfully completed saves at cursors $p_1,\ldots,p_K$, SLICE writes
\begin{equation}
W_{\mathrm{total}} = W_{\mathrm{base}} + \sum_{i=1}^{K} W_s(p_i) + W_{\mathrm{failed}},
\label{eq:nvm-writes}
\end{equation}
words to NVM, where $W_{\mathrm{base}}$ counts every write outside save attempts, including result management, any NVM-resident working buffers, recovery, and work repeated after a failure; $W_s(p)$ denotes the NVM word writes required to save the live state at position $p$ (\cref{subsec:dataflow} reports its size); and $W_{\mathrm{failed}}$ counts the writes of interrupted save attempts. A save writes only the live state at that point, so the application pays for persistence only when it decides that progress is worth keeping, for example once when power is about to fail. \Cref{tab:intermittency} evaluates SLICE with one save per inference, and we discuss more frequent saves below.

\noindent \textbf{Method.} Every engine runs on the same host harness (\cref{sec:eval-setup}), which counts every store that the complete implementation makes to an emulated nonvolatile memory (NVM) section and injects an unwarned brownout at a specified MAC operation. A brownout discards all volatile state, and the engine resumes from its persisted state.
We interrupt each of 100 inferences once, at fractions $i/101$ of the engine's uninterrupted MAC work, for $i=1,\ldots,100$. These evenly spaced positions sample failures uniformly across the inference. Every engine receives the same normalized positions. For the 100-inference job, NVM word writes and the number of repeated MAC operations are recorded. Every interrupted inference produced the same output as the same engine's uninterrupted execution.

\noindent \textbf{Configurations.} The baselines run as configured in \cref{sec:eval-setup}. SLICE uses a fixed checkpoint schedule rather than a runtime policy: every inference saves its live state once, at the first work-unit boundary after 50\% of its MACs, regardless of when the failure occurs. We use the output-stationary build, in which a work unit is one output element, so the checkpoint falls within a layer: layer~3 of a six-layer CNN (cnn6) and layer~4 of an eight-layer CNN (cnn8). For failures uniformly distributed over an inference, $K$ checkpoints placed at fractions $j/(K+1)$ minimize the expected repeated work, to $1/(2(K+1))$ of an inference, so a single checkpoint at 50\% repeats 25\% on average. Because these failures are unwarned, this fixed schedule is a conservative setting for SLICE: when the platform warns of an impending failure, as in the camera prototype (\cref{sec:eval-camera}), the application can save at the next unit boundary instead, so that a failure repeats at most the interrupted unit. Activations remain in SRAM, so SLICE writes NVM only for the checkpoint, the result commit, and its retirement. On the MSP430FR5994, this holds for cnn6, whose two activation buffers (1,152 and 1,600\,B) fit in the 8\,KB of SRAM, but not for cnn8, whose buffers (6,272 and 8,192\,B) do not; the harness likewise keeps TFLM+SunSift's tensor arena in SRAM. We therefore also run SLICE with its activations in FRAM, the configuration deployable on that board: each output is then written once, and a save commits only the cursor.



\begin{table*}[t]
\centering
\caption{NVM writes and repeated work on the host harness over 100 inferences, each interrupted once at an evenly spaced position. SLICE keeps its activations in SRAM; SLICE, act.\ in FRAM keeps them in FRAM, as cnn8 requires on the MSP430FR5994. $\times$SLICE: writes relative to SLICE (activations in SRAM, one checkpoint). Repeated: repeated MACs as a share of the uninterrupted work.}
\vspace{-1em}
\label{tab:intermittency}
\footnotesize
\setlength{\tabcolsep}{7pt}
\renewcommand{\arraystretch}{1.1}
\begin{tabular}{@{}lrrrrrr@{}}
\toprule
& \multicolumn{3}{c}{cnn6 (0.32\,M MACs)} & \multicolumn{3}{c}{cnn8 (5.5\,M MACs)} \\
\cmidrule(lr){2-4}\cmidrule(l){5-7}
System & NVM writes & $\times$SLICE & Repeated (\%) & NVM writes & $\times$SLICE & Repeated (\%) \\
\midrule
\rowcolor{blue!6}SLICE & 78.1\,K & 1 & 25.0 & 0.40\,M & 1 & 25.0 \\
\rowcolor{blue!6}SLICE, act.\ in FRAM & 666\,K & 8.5 & 17.3 & 4.20\,M & 10.6 & 17.8 \\
TFLM+SunSift & 310\,K & 4.0 & 13.4 & 1.90\,M & 4.8 & 11.8 \\
\midrule
Lupe & 6.9\,M & 88 & $<$0.05 & 46\,M & 116 & $<$0.01 \\
TAILS & 25.1\,M & 322 & $<$0.05 & 327\,M & 824 & $<$0.01 \\
HAWAII & 47.6\,M & 610 & $<$0.05 & 846\,M & 2,132 & $<$0.01 \\
SONIC & 96.7\,M & 1,239 & $<$0.05 & 1,353\,M & 3,409 & $<$0.01 \\
\bottomrule
\end{tabular}
\vspace{-1.5em}
\end{table*}

\noindent \textbf{Writes versus repeated work.} \Cref{tab:intermittency} separates the systems into two groups. SONIC, TAILS, HAWAII, and Lupe persist progress during execution, meaning a failure repeats less than 0.05\% of the job's MACs. They pay for this with 88--1{,}239$\times$ more NVM stores than SLICE on cnn6, and 116--3{,}409$\times$ more on cnn8. SLICE repeats 25\% of the job, matching the expected loss of a single checkpoint at the midpoint of each inference. TFLM+SunSift persists layer outputs at every layer boundary and lands between the two groups: it stores 4.0--4.8$\times$ more than SLICE and repeats 12--14\% of the job, an amount determined by where the network's layer boundaries fall. Because SLICE's schedule is a configuration choice, its position on this trade-off can be adjusted: with three checkpoints at 25, 50, and 75\% of the MACs, repeated work falls to 12.5\% of the job for 2.6--2.9$\times$ more stores. This configuration matches TFLM+SunSift's \cmmnt{TFLM's} repeated work with 27--45\% fewer stores, independently of the layer structure, and still stores 30--44$\times$ less than Lupe. Measured another way, one save costs SLICE about 4\,K words on cnn8, against about 460\,K words written by Lupe per interrupted inference, so an application could save more than 100 times per inference before SLICE wrote as much as Lupe. With its activations in FRAM, SLICE writes every output once, so its stores grow by 8.5--10.6$\times$; on cnn8 it still writes 11$\times$ fewer words than Lupe and 78--322$\times$ fewer than TAILS, HAWAII, and SONIC, and it repeats only 17.8\% of the job, because completed outputs already persist.

\noindent \textbf{Scaling with network size.} From cnn6 to cnn8, the MAC operations per inference grow by 17$\times$. The NVM stores of the continuously persisting systems grow by 6.7--17.8$\times$, roughly in proportion to the work they protect. SLICE's stores grow by only 5.1$\times$, because a checkpoint scales with the live activations at the checkpoint rather than with the work performed. The gap between SLICE and every baseline therefore widens from the smaller to the larger network.

\noindent \textbf{Several failures per inference.} The study above interrupts each inference once. To cover inferences that span several power cycles, we also inject $F=1,2,4,8$ unwarned failures per inference, one per $1/F$ of the engine's executed work, again over 100 inferences with evenly spaced phases; $F=1$ reproduces the single-failure results exactly. We run SLICE with its fixed schedule and with a warned save, in which the application learns of each failure one work unit in advance and saves at that boundary, an idealized form of the voltage policy of the camera prototype (\cref{sec:eval-camera}). The other systems receive no warning; this does not affect the four that persist continuously, and TFLM+SunSift saves at every layer boundary as above. \Cref{tab:fsweep} shows cnn8; cnn6 follows the same pattern. The continuously persisting baselines' writes remain approximately constant with $F$, because they persist progress throughout every inference regardless of failures. With a warned save, SLICE's writes grow with the number of failures, about one live-state save each, and its repeated work stays at or below 0.3\%; at $F=8$ it still writes 16--19$\times$ fewer words than Lupe on cnn6 and cnn8. With activations in FRAM, a warned save commits only the cursor, so SLICE writes 33.0\,K words per cnn8 inference at every $F$, 14$\times$ fewer than Lupe, and repeats no work. A fixed schedule, in contrast, loses the work between checkpoints once failures outnumber them: with one checkpoint, repeated work rises from 25\% of an inference at $F=1$ to 94\% at $F=8$. In this experiment the inference still completes because the failures stop after $F$; if failures kept arriving more often than the checkpoints, a fixed schedule would not finish. This is why SLICE leaves the decision of when to save to the application.

\begin{table}[t]
\centering
\caption{NVM writes per inference and repeated work (\% of one inference) on cnn8 with $F$ failures per inference, unwarned except in the warned SLICE rows (host harness, mean of 100 inferences). Warned: SLICE saves at the work-unit boundary before each failure.}
\vspace{-1em}
\label{tab:fsweep}
\footnotesize
\scriptsize\setlength{\tabcolsep}{3pt}
\renewcommand{\arraystretch}{1.1}
\begin{tabular}{@{}lrrrr@{}}
\toprule
System & $F=1$ & $F=2$ & $F=4$ & $F=8$ \\
\midrule
\rowcolor{blue!6}SLICE, fixed (1 ckpt) & 4.0\,K / 25 & 4.0\,K / 75 & 4.0\,K / 88 & 4.0\,K / 94 \\
\rowcolor{blue!6}SLICE, warned & 3.4\,K / 0 & 6.8\,K / 0 & 13.5\,K / 0 & 23.7\,K / 0 \\
\rowcolor{blue!6}SLICE, warned, act.\ (FRAM) & 33.0\,K / 0 & 33.0\,K / 0 & 33.0\,K / 0 & 33.0\,K / 0 \\
TFLM+SunSift & 19.0\,K / 12 & 22.6\,K / 29 & 29.7\,K / 50 & 40.6\,K / 91 \\
Lupe & 460\,K / 0 & 460\,K / 0 & 460\,K / 0 & 460\,K / 0 \\
TAILS & 3.27\,M / 0 & 3.27\,M / 0 & 3.27\,M / 0 & 3.27\,M / 0 \\
HAWAII & 8.46\,M / 0 & 8.46\,M / 0 & 8.46\,M / 0 & 8.46\,M / 0 \\
SONIC & 13.5\,M / 0 & 13.5\,M / 0 & 13.5\,M / 0 & 13.5\,M / 0 \\
\bottomrule
\end{tabular}
\vspace{-1.5em}
\end{table}

\noindent \textbf{Energy and write time.} Under the energy model of \cref{sec:eval-setup}, on cnn8, NVM stores account for 50--73\% of the estimated \cmmnt{this} energy for TAILS, HAWAII, and SONIC and 13\% for Lupe, compared with 0.1\% for SLICE. Per inference, the stores alone occupy 0.82--3.4\,s of FRAM write time for TAILS, HAWAII, and SONIC and 0.12\,s for Lupe, compared with about 1\,ms for SLICE. These shares depend on the assumed store cost: between one and eight cycles per store, HAWAII's share ranges from 40\% to 84\%. The comparison with Lupe is closer. 
With one checkpoint, SLICE's estimated energy over 100 cnn8 inferences exceeds Lupe's by 9\% (584 versus 535\,mJ); with three checkpoints, it is 1.5\% lower (527\,mJ). 
Against Lupe, SLICE's advantage therefore lies in NVM traffic and endurance rather than total energy, and three checkpoints are enough to match Lupe's energy.


\noindent \textbf{Endurance.} None of the systems distributes writes across NVM cells, so the most frequently written word determines the device's lifetime. The harness measures this word directly, by address. On cnn8 it is written $5.8\times10^{6}$ times per inference by SONIC, $5.8\times10^{5}$ by HAWAII, $2.6\times10^{5}$ by TAILS, and $6.4\times10^{4}$ by Lupe, but only 3 times by SLICE with one save per inference, and 16 times when its activations reside in FRAM. Dividing a memory's rated endurance by these counts gives an analytical projection of its lifetime; it assumes that writes are not spread across cells and that each write to the most frequently written word costs one program cycle. The Apollo4's MRAM programs 16~B units; SLICE writes only whole units, its header is one unit, so its count is exact, whereas a baseline whose hot variables share a unit would wear it at least as fast as projected. On a memory rated for $10^{5}$ cycles, such as the Apollo4's MRAM~\cite{apollo4ds}, the most frequently written word of SONIC, HAWAII, and TAILS would exceed its rating within the first inference and Lupe's within the second, while SLICE's would last $3.3\times10^{4}$ inferences with two slots, a projection that assumes its activations fit in SRAM, as they do on the Apollo4. These four systems target the MSP430 only, so the projection applies their measured write patterns to such a memory rather than observing wear on it. Rotating checkpoint records over more than two slots would extend SLICE's projection proportionally.

\subsection{Dataflow and Checkpoint Cost}
\label{subsec:dataflow}
This subsection compares the two dataflows on the Apollo4~Plus, using LeNet and a nine-layer Fashion-MNIST CNN (F-MNIST in \cref{tab:dataflow}). F-MNIST is distinct from the VGG-style CNN of \cref{sec:eval-performance}: it has six unpadded $3\times3$ convolutions, two average-pooling layers, and one dense layer, about 519\,k weights and 2.06\,M MACs per inference, and reaches 92.97\% int8 accuracy; at this size it does not fit the MSP430FR5994's FRAM, so it is evaluated on the Apollo4 only. Record sizes come from host sweeps over every stop point; compute times are warm Apollo4 measurements with checkpoint writes disabled.

\begin{table}[t]
\centering
\caption{Checkpoint records (host sweeps, packing on, every position weighted equally, 16~B header included) and Apollo4 warm compute per work-call budget in units (mean of 300 inferences, NVM writes locked).}
\vspace{-1em}
\label{tab:dataflow}
\footnotesize
\setlength{\tabcolsep}{2.2pt}
\begin{tabular}{llrrrrrr}
\toprule
 & & & \multicolumn{2}{c}{Record (B)} & \multicolumn{3}{c}{Compute (ms) at budget} \\
\cmidrule(lr){4-5}\cmidrule(lr){6-8}
Model & DF & Stops & Max & Mean & 1 & 8 & Whole \\
\midrule
LeNet   & OS & 8,094  & 4,880 & 2,570 & 38.34  & 13.03 & 9.53 \\
LeNet   & IS & 2,318  & 6,560 & 3,349 & 21.10  & 15.15 & 13.75 \\
F-MNIST & OS & 20,506 & 5,600 & 3,496 & 119.90 & 47.97 & 38.67 \\
F-MNIST & IS$^{a}$ & 3,192 & 6,592 & 4,384 & 54.59 & 45.50 & 43.89 \\
\bottomrule
\end{tabular}
\\[0.2em]
\raggedright\scriptsize $^{a}$IS SIMD path with an input-channel capacity of 160.
\vspace{-2em}
\end{table}

OS exposes 3.5--6.4$\times$ as many boundaries as IS in the two CNNs, with mean packed record sizes 20--23\% smaller (\cref{tab:dataflow}). These are model-specific observations, not a general ordering of the dataflows. At one unit per call, LeNet takes 21.10~ms in IS and 38.34~ms in OS; with a whole-inference budget, OS takes 9.53~ms and IS takes 13.75~ms. Fewer, larger IS units amortize call overhead at small budgets, so equal unit budgets compare neither equal work nor equal interruption latency. A budget of eight units brings LeNet OS within 1.37$\times$ its whole-inference execution time.

\noindent \textbf{Save and restore cost.} In the Apollo4 reset campaigns of \cref{sec:eval-correctness} (packing off), save time grows linearly with the record: about 170\,\textmu s plus 0.46\,ms per KB in OS, and 307\,\textmu s plus 0.51\,ms per KB in IS, so the cost of a save follows the live state at the stop rather than the model size. Median saves took 1.15\,ms in OS and 2.60\,ms in IS for median records of 2,136 and 4,368\,B, about 87\% of it NVM programming, and median restores took 0.15 and 0.32\,ms. Packing acts only on open partial sums, so it leaves OS records unchanged; the board's median OS record is below the host mean in \cref{tab:dataflow} because it is taken over the positions where saves landed, not over all positions. On the MSP430FR5994, a save took a small fraction of a LeNet inference: 7.76\,ms (2.4\% of the 322\,ms inference) for 4,946\,B written per save, with one save per inference taken at LeNet's largest live state. The restore interval took 50.6\,ms (15.7\% of the 322\,ms inference) and includes the record check, a policy check and a context clear before the restore; both measurement clocks are nominal and uncalibrated, and the restore clock has a resolution of about 0.8\,ms.

\subsection{System Validation}
\label{sec:eval-validation}
The following experiments validate numerical correctness, intra-inference recovery under injected failures, and end-to-end sensing and inference under physical power failures.

\subsubsection{Correctness and Recovery}
\label{sec:eval-correctness}
\textbf{Numerical agreement.} A pass requires every int8 output to equal the TFLite reference~\cite{tensorflowref}, which is stricter than matching the label. On the host, SLICE matches the reference on all 10,000 MNIST test images for LeNet in both dataflows, and on all 10,000 Fashion-MNIST test images for F-MNIST (\cref{subsec:dataflow}); work-call budgets as small as one unit change no output. On the host, SLICE matches the TFLite reference on all 10,000 CIFAR-10 test
images for ResNet-8 and on 120 feature inputs for DS-CNN. On the Apollo4, SLICE passes on all 100 LeNet and F-MNIST cases at every budget of \cref{tab:dataflow}.

\noindent \textbf{Recovery.} On the host, we saved, wiped the working state, restored, and completed from every stop point of 20 inputs per model and dataflow for LeNet and F-MNIST (46,380 to 410,140 stop points per run); every restore was exact. For ResNet-8, we saved, wiped the working state, restored, and completed from every one of its 114,773 stop points, including those inside each residual branch, for 10 inputs; every restore was exact. For DS-CNN, whose saves copy the live state into a checkpoint slot, we did the same from every one of its 72,077 stop points, including all 32,000 inside its four depthwise layers and all 32,000 inside its four pointwise layers, for 20 feature rows; every restore was exact.
A save cut short made restore fall back to the older record, and a corrupted newest record made it fall back to the older valid one. On the Apollo4, a 200-trial debugger-reset campaign per dataflow on LeNet, with most resets timed to hit the save window, produced no wrong output: every resume that finished reporting before the next reset was bit-exact (176 of 183 in OS, 178 of 182 in IS), and 37 OS and 35 IS trials interrupted a save in progress, exercising the two-slot commit protocol on hardware.
On the MSP430FR5994, two earlier SLICE builds completed 200 jobs each under 78 and 125 injected software resets; HAWAII completed 500 jobs across 995 resets, TAILS 200 across 398, and SONIC 109 across 217, and every completed job matched its reference. Because these campaigns use different builds and reset counts, they support functional recovery rather than a reliability ranking. Physical power loss is exercised by the camera prototype (\cref{sec:eval-camera}).

\subsubsection{Camera Pipeline under Real Power Failures}
\label{sec:eval-camera}
We demonstrate SLICE in a camera pipeline on an Apollo4~Plus EVB, acquiring and classifying a fixed LCD digit across real power failures. Unlike the predetermined checkpoints in \cref{sec:eval-intermittency}, this prototype uses a BISen-style voltage-driven application policy~\cite{bisen}, extended to preserve partial camera acquisition. 

\begin{figure}[t]
\centering
\includegraphics[width=0.8\columnwidth]{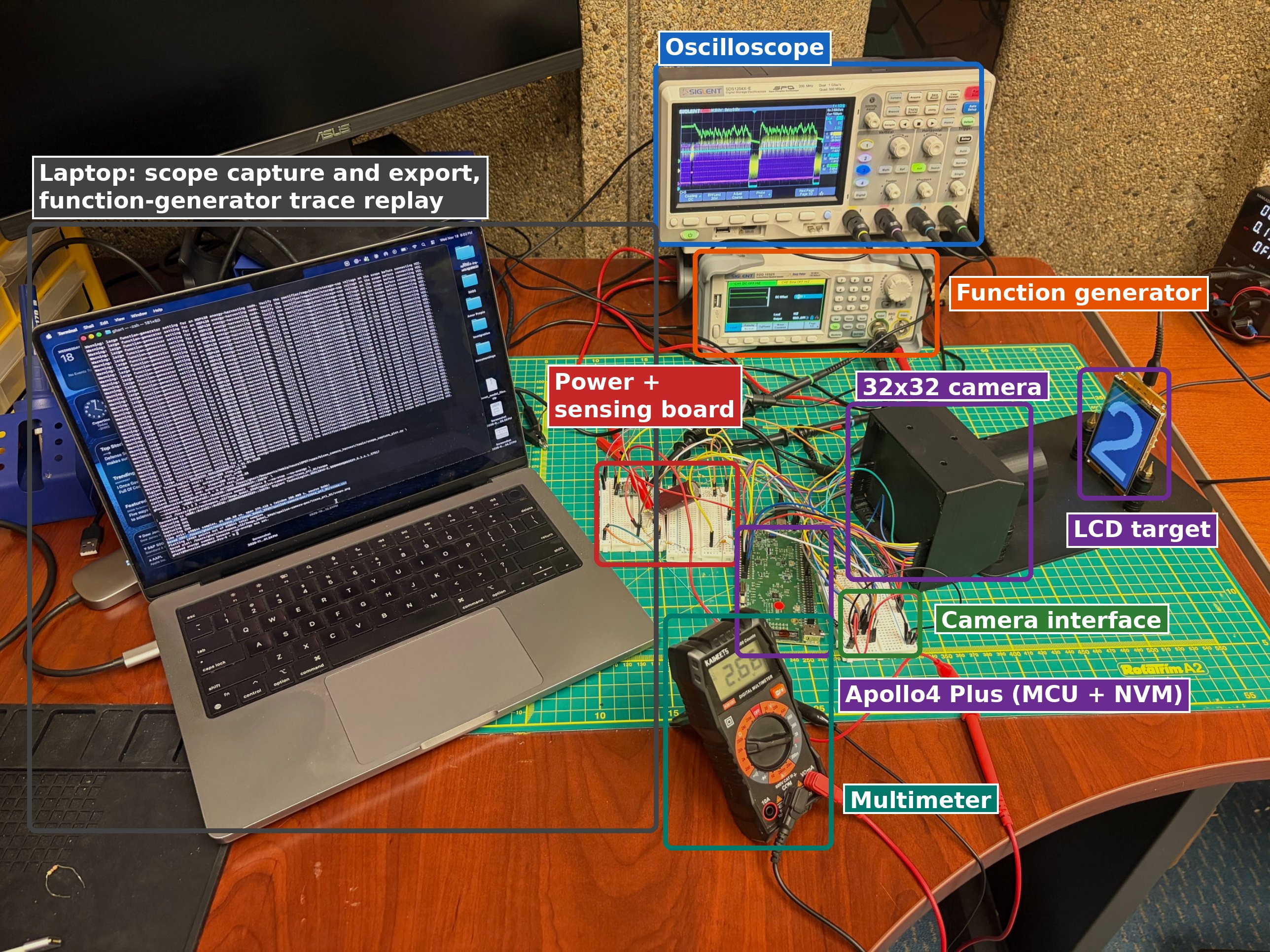}
\vspace{-1em}
\caption{Camera prototype used in the intermittent-power experiment; components are labeled in the photo and described in \cref{sec:eval-camera}.}
\label{fig:camera-setup}
\vspace{-1.5em}
\end{figure}

\noindent \textbf{Experimental setup.} \Cref{fig:camera-setup} shows the prototype. An Apollo4~Plus evaluation board runs the output-stationary SIMD build of SLICE at 192\,MHz and reads a $32\times32$ phototransistor camera through its ADC. The camera faces an LCD that displays a handwritten-style digit~2. A function generator charges a 10\,mF capacitor, and a DC--DC buck converter regulates the capacitor voltage to the board's supply. When the capacitor voltage falls below the converter's operating range, the board browns out and loses all volatile state, as in a deployed harvesting node. A resistive divider lets the firmware read the capacitor voltage through a second ADC channel. The firmware encodes its current state (acquisition, inference, checkpoint write, restore, or sleep) on a DAC output, which the oscilloscope records together with the capacitor voltage and the regulated MCU rail. No debug or USB connection is attached during intermittent runs.

\noindent \textbf{Job and policy.} A job is one frame: 1,024 pixel acquisitions, preprocessing, and classification by a seven-layer LeNet-style network (\cref{subsec:camera}). Under continuous power at 2.09\,V, acquisition takes 3.74\,s and 61.8\,mJ, whereas an inference costs less than 0.5\,mJ, so most of a job's energy is spent sensing.
Work starts or resumes once the reservoir exceeds 6.8\,V; below 6.2\,V the policy stops at the next unit boundary and waits with SRAM retained, without writing NVM; below 5.8\,V it checkpoints any progress made since the last save, together with the pixel cursor and partial frame. A completion record prevents a finished job from being acquired again. These are configured thresholds, not verified worst-case bounds.

\noindent \textbf{Power input.} The generator replays a profile derived from a recorded harvesting trace, downsampled to 200 points of 0.1\,s, scaled to a 7.4\,V maximum, and cubically attenuated; the three strongest points are held for 2.3\,s so that the reservoir can occasionally reach the start threshold. Each 26.6\,s pass is followed by 35\,s with the output off. The profile emulates intermittent harvesting rather than reproducing the original trace, and its values are commanded voltages, not delivered power.

\begin{figure}[t]
\centering
\input{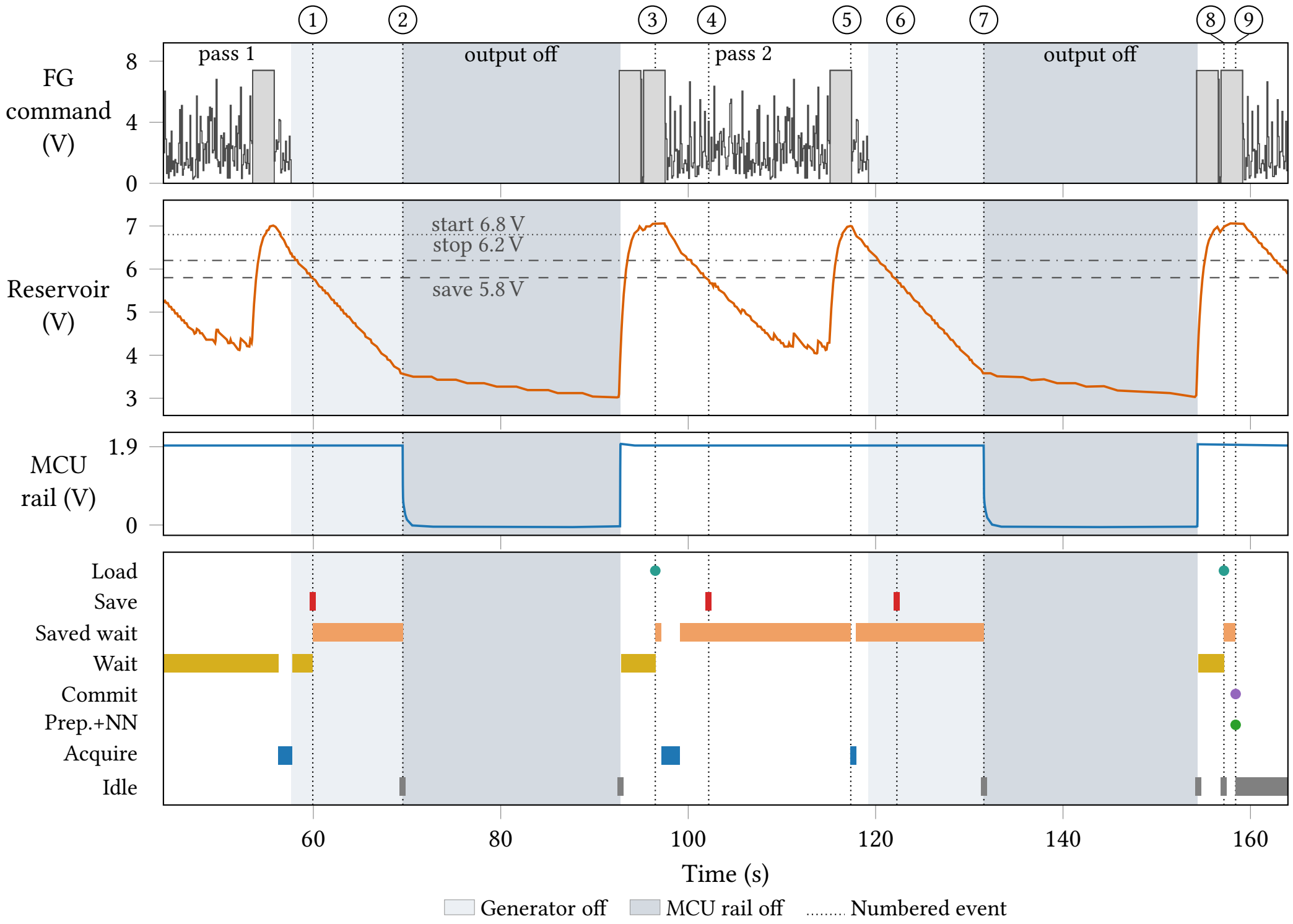}
\vspace{-2em}
\caption{Camera job under intermittent power. From top: function-generator command, reservoir voltage with the nominal start, stop, and save thresholds, regulated MCU rail, and decoded firmware state. Light shading marks generator-off intervals and dark shading marks intervals with the MCU rail off. \textcircled{1}~The board saves its partial frame; \textcircled{2}~the rail collapses. \textcircled{3}~After power returns, it loads the checkpoint and resumes acquisition. \textcircled{4}~It saves again during the input pass while the generator is on, and \textcircled{5}~resumes from SRAM without reloading, completing the frame. \textcircled{6}~It saves the completed frame; \textcircled{7}~the rail collapses again. \textcircled{8}~After power returns, it loads the checkpoint and \textcircled{9}~runs inference and commits the result. The 2.3\,s flat segments at 7.4\,V are recharge holds in the replayed profile. Brief events are drawn at a minimum visible width.}
\label{fig:camera-trace}
\vspace{-1.5em}
\end{figure}

\noindent \textbf{Results.} \Cref{fig:camera-trace} shows the selected job; a job under steady supply before the replay is not counted. The job begins acquiring at 56.3\,s, once the reservoir passes the start threshold, and stops near the stop threshold without writing NVM. When the reservoir reaches the save threshold, the policy checkpoints the partial frame~\textcircled{1}, and the MCU rail then collapses for 22.8\,s~\textcircled{2}. When power returns, the board boots, waits for the start threshold, loads the checkpoint, and continues acquiring~\textcircled{3}. A second checkpoint falls within the input pass while the generator is still on~\textcircled{4}; the rail does not collapse, so when the reservoir recovers the board continues from SRAM without reloading and completes the frame~\textcircled{5}. Acquisition thus spans three bursts that together equal one full frame. The board saves the completed frame~\textcircled{6} before a second outage of 22.4\,s~\textcircled{7}. After the second load~\textcircled{8}, it runs preprocessing and inference in 10\,ms and commits the result at 158.4\,s~\textcircled{9}, 102\,s after acquisition began. The board classified the digit correctly as~2, as verified by the operator.
On later power returns, the completion record keeps the board idle rather than acquiring the frame again. Each checkpoint occupies 1.6--2.4\,ms of the sampled state signal.

\noindent \textbf{Ease of integration.} In the camera firmware, all persistence glue is one 71-line C file that calls SLICE's checkpoint library: at boot it restores the newest acquisition or inference record, a save is dispatched to the partial frame or to the inference depending on the job's phase, finished jobs are retired, and a two-slot completion record prevents a finished frame from being repeated. The engine and kernels are those of the uninterrupted build, and no other application code touches SLICE's persistence.


\noindent \textbf{Scope.} This experiment is run on a static scene, which demonstrates the mechanism rather than measuring accuracy or efficiency. The evidence for continuation is the oscilloscope record of checkpoints, power loss, loads, and continued work, together with a post-run verification of the restored cursor value. Both outages fell in generator-off intervals. \cmmnt{Preprocessing still executes as one indivisible step, so a brownout during preprocessing would repeat it, and a frame resumed after a long outage may no longer reflect the current scene; whether to resume or discard such a frame is an application decision that SLICE exposes but does not make.}A frame resumed after a long outage may no longer reflect the current scene; because SLICE exposes its saved state, the application decides whether to resume or discard such a frame. In this run, both physical outages occur during acquisition or before inference, not inside a CNN layer. The experiment therefore validates application-level continuation under real power loss; recovery inside an inference is validated by the host sweeps over every stop point and the reset campaigns of \cref{sec:eval-correctness}.


\section{Conclusion}
\label{sec:conclusion}
SLICE shows that efficient neural inference and intermittent execution need not be traded against each other. Because a stop point need not be a recovery point, SLICE separates where computation stops, what must be preserved, and when the application preserves it. Its compact int8 engine, with static deployment and hardware-accelerated kernels, achieves the lowest latency among the evaluated configurations on the MSP430FR5994 and runs 1.58$\times$ faster than TFLM with CMSIS-NN kernels on the Apollo4. Static memory management and int8 storage enable models with up to 2.4$\times$ as many weights as the evaluated intermittent frameworks and 11\% more than TFLM, including ResNet-8, which no evaluated baseline fits at \texttt{-O2}. Its output- and input-stationary dataflows define a compact live state at every work-unit boundary, and, with SRAM-resident activations and one checkpoint
per inference, SLICE reduces NVM traffic by 88--3,409$\times$ under injected failures relative to continuously persisting frameworks, with the repeated work set by the application's checkpoint schedule. Because only the NVM backend and optional kernels depend on the platform, the same framework runs on FRAM and MRAM microcontrollers, with a camera pipeline demonstrating persistent acquisition and successful inference under intermittent power. SLICE thus delivers efficient, compact inference and makes intermittent execution an independently controlled capability rather than an overhead of every computation.

\cmmnt{Previous conclusion: SLICE connects explicit inference progress, dataflow-dependent live-state preservation, and application-controlled persistence through a resumable quantized runtime. Its OS and IS implementations show how loop order affects boundary granularity, retained accumulators, checkpoint size, and stepping overhead while preserving eligible hardware kernels. Implementations on two platforms and their nonvolatile memories demonstrate functional recovery within the evaluated conditions, including a camera pipeline that completes acquisition and classification across real power failures.
Positioned against SONIC, TAILS, HAWAII, Lupe, and TFLM, SLICE contributes a concrete execution and state interface for studying the cost of policy-controlled snapshots. The current evidence supports efficient, compact inference, since SLICE fits and runs models that no baseline can link, and shows that deferring persistence to a few application-chosen checkpoints reduces NVM writes and FRAM wear by orders of magnitude, at the cost of repeating the work since the last checkpoint. It does not establish universal checkpointing gains or superiority over Lupe, whose tuned build remains faster under constant power. Measured energy and latency under matched intermittent power, with verified commit semantics, will determine when this interface delivers an end-to-end intermittent-inference advantage.}

\begin{acks}
This work is supported in part by the National Science Foundation under Grant Nos. 2504839 and 2447566.
\end{acks}

%
%

\bibliographystyle{ACM-Reference-Format}
\bibliography{references}

\end{document}